\documentclass[letterpaper,10pt,conference]{ieeeconf}
\usepackage{times}
\usepackage{booktabs}
\usepackage{graphicx}
\usepackage{amsmath,amssymb}
\usepackage{xcolor}
\usepackage{tikz}
\usepackage{tabularx}
\usetikzlibrary{arrows.meta,positioning,fit}
\usepackage[hidelinks]{hyperref}
\hypersetup{
  pdftitle={Act to See: Evolving Articulated Memory for Vision-Language Manipulation},
  pdfauthor={Yifeng Liu, Yuzhen Chen, Bingyang Wang, Chengqi Li, Jingyi Lu, Han Li， Yuelei Li, Mazeyu Ji, , KC Zhou, Mengyu Wang, Fangneng Zhan},
  pdfsubject={Robotics (cs.RO)}
}
\graphicspath{{figures/}}

\begin{document}
\title{Act to See: Evolving Articulated Memory for Vision-Language Manipulation}

\author{
Yifeng Liu$^{1,*}$, 
Yuzhen Chen$^{2,*}$, 
Bingyang Wang$^{3,*}$, 
Chengqi Li$^{4}$, 
Jingyi Lu$^{3}$, \\
Han Li$^{5}$, 
Yuelei Li$^{6}$, 
Mazeyu Ji$^{3}$, 
KC Zhou$^{1,2}$, 
Mengyu Wang$^{2,\dagger}$, 
Fangneng Zhan$^{3,\dagger}$\\[4pt]
\small $^{1}$Massachusetts Institute of Technology \quad
$^{2}$Harvard University \quad
$^{3}$The Hong Kong University of Science and Technology \\
\small $^{4}$Eindhoven University of Technology \quad
$^{5}$University of Cambridge
$^{6}$California Institute of Technology \\
\small $^{*}$Equal contribution as first authors. \quad $^{\dagger}$Joint supervision. \\
\small Project page: \url{https://lauyihong.github.io/act2see/}
}

\maketitle

\begin{abstract}
An articulated object's appearance does not fully specify how a robot should interact with it. A short interaction can reveal part of the object's kinematics, but planning subsequent actions requires retaining and updating this kinematic knowledge alongside task progress and interaction outcomes. We present Act2See, a vision-language-model-guided framework that maintains this information as structured memory for a single-arm robot. The memory comprises an explicit URDF representing the object’s geometry and joint parameters, together with separately recorded task progress and interaction outcomes. A mission planner combines this memory with the current observation to decide whether to probe for additional evidence, manipulate the object, or stop interacting with the current target. Each executed interaction updates the structured memory. RGB-D observations and tool-center-point trajectories update its joint estimates, while aligned depth observations are fused to update its part geometry. These geometric and kinematic components are stored in the URDF and guide subsequent linear or circular manipulation. Task progress and action outcomes update the remaining memory components, which the planner uses together with the URDF to select the next action. We evaluate articulated reconstruction and compare two system ablations of sequential planning and reconstruction against Full Act2See and a prior-axis condition initialized from an axis estimated and retained during a preceding Act2See interaction. In fixed real-robot setups, Act2See succeeds in 5/5 drawer runs and 4/5 door runs under a qualitative visual success criterion; single memory-disabled and prior-memory cases illustrate how retained structure changes subsequent behavior.  Code and project details are available at \url{https://lauyihong.github.io/act2see/}.
% The study examines articulated reconstruction, four planning conditions, and deployment on a real robot. 
% The study examines articulated reconstruction and compares four planning conditions, complemented by a real-robot proof of concept.
% Its focus is coarse geometry and kinematic structure for manipulation; surface fidelity is not quantified. The evaluation distinguishes joint estimation and task completion from surface fidelity, and identifies contact stability and limited articulation motion as practical constraints on the pipeline.
% The system maintains several types of memory: the object’s geometry and joint parameters which are stored in URDF, task progress and action outcomes which are recorded separately. The mission planner combines these memory components with the current observation to decide whether to probe, manipulate the object, or stop interacting with the current target.
% 
% RGB-D observations and tool-center-point trajectories support joint estimation, while segmented depth observations are aligned to a canonical configuration and fused into per-part geometry. The resulting geometry and joint estimates update the URDF, whose joint directions and axis lines parameterize subsequent linear and circular manipulation paths. RGB-D observations and tool-center-point trajectories support joint estimation; segmented depth observations are registered to a canonical configuration and fused into per-part geometry. Estimated joint directions and axis lines then parameterize linear and circular manipulation paths.
\end{abstract}

\begin{figure}[h!]
    \centering
    \includegraphics[width=\linewidth]{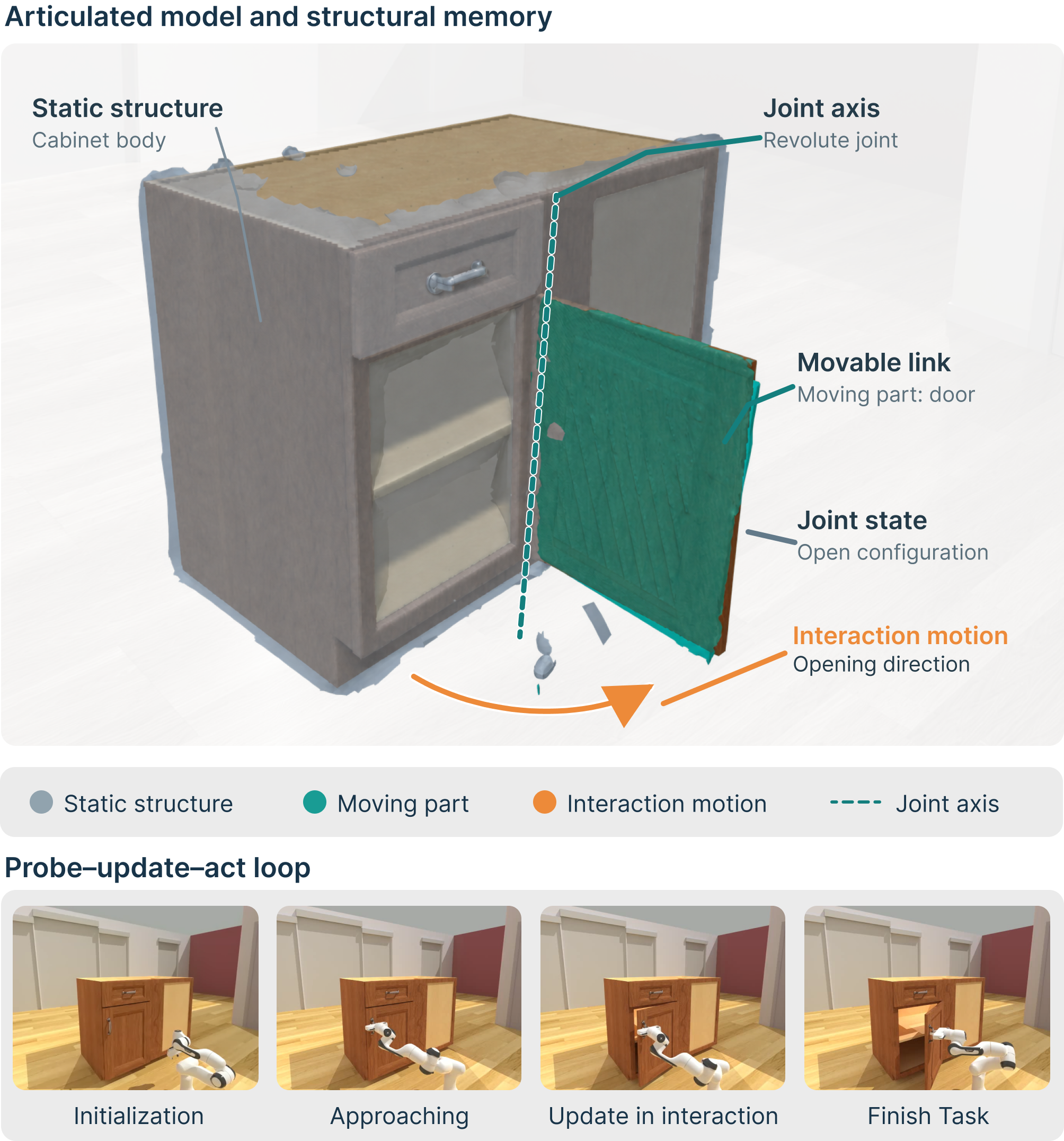}
    \caption{\textbf{Act2See} turns robot interaction into an evolving articulated model. A VLM-guided robot probes an unknown articulated object, updates an explicit URDF from observed part motion, and uses the recovered joint structure to generate subsequent manipulation trajectories.}
    \label{fig:teaser}
\end{figure}

\section{Introduction}
\label{sec:introduction}

Opening a drawer or a hinged door requires a robot to follow the object's kinematic constraints. 
% A language instruction may identify the desired outcome, and a visual observation may reveal a handle, yet neither necessarily determines the joint axis or a feasible motion path. Vision-language models can guide manipulation from semantic and geometric cues~\cite{voxposer, lmm3dp, openvla, xu2024vlmgroundervlmagentzeroshot, peract}. For articulated objects, however, the robot can also acquire information by moving the part. 
A language instruction can specify the desired outcome, while visual observations can identify relevant interaction points, such as a handle. Vision-language models combine these complementary sources of language and geometric information to guide manipulation~\cite{voxposer, lmm3dp, openvla, xu2024vlmgroundervlmagentzeroshot, peract}. For articulated objects, however, these cues alone may not reveal the underlying joint axis or a feasible motion trajectory.
For this case, physical interaction can provide an additional source of information: by moving a part and observing its response, the robot can infer the object's kinematic structure. The key challenge is to convert this interaction experience into structured memory that guides subsequent motion.

% A language instruction can specify the desired outcome, while visual observations can identify relevant interaction points, such as a handle. However, these cues alone may not reveal the underlying joint axis or a feasible motion trajectory. Vision-language models can leverage semantic and geometric cues to guide manipulation~\cite{voxposer, lmm3dp, openvla, xu2024vlmgroundervlmagentzeroshot, peract}. For articulated objects, interaction provides an additional source of information: by moving a part and observing its response, the robot can infer the object's kinematic structure.
% The key challenge is to convert this interaction experience into information that guides subsequent motion.

% Consider a robot facing a closed cabinet. The first image supports a grasp proposal, but the visible front may belong to a sliding drawer or a rotating door. A short pull produces evidence about the motion. That evidence can identify a translation direction or constrain a hinge axis, and the changing view can expose previously hidden surfaces. If the robot discards the result, a later action must infer the same structure again. If it retains only a text history, the relation between an observation such as ``the door rotated'' and the three-dimensional axis required by the controller remains implicit.
Consider a robot facing a closed cabinet. The initial observation may support a grasp on a visible handle, but it may not reveal whether the front panel is a sliding drawer or a hinged door. After grasping the handle, a short exploratory pull provides interaction evidence. The observed displacement can reveal a translation direction or constrain a hinge axis. To guide subsequent motion, the robot must retain this evidence in a spatially grounded form. Discarding it forces the robot to infer the same kinematic structure again. Storing only a textual history is also insufficient: a record stating that ``the door rotated'' does not explicitly represent the relationship between the observed motion and the three-dimensional joint parameters required for control.

Existing methods infer the kinematic structure of articulated objects from images, point clouds, or recorded motion~\cite{jiang2022ditto,liu2023paris,le2025articulateanything,mandi2024real2code,liu2025videoartgs}. Robot See Robot Do~\cite{kerr2024robotsee}, for example, estimates part motion from a static scan and a monocular human demonstration, and then plans a robot trajectory that reproduces the observed motion. A complementary line of work actively probes objects and uses the resulting contact-induced motion to estimate their articulation~\cite{hausman2015active,ning2023where2explore,jiang2024dexsim2real2}. 
Together, these methods demonstrate that an object's kinematic structure can be recovered from passive observations or active interaction. For sequential manipulation, however, the inferred geometry and motion constraints must also be retained and updated as new evidence becomes available. This requirement motivates a shared, spatially grounded representation that integrates observations over time and supports both task-level reasoning and motion generation.

% Existing methods reconstruct articulated objects from images, point clouds, or recorded motion~\cite{jiang2022ditto,liu2023paris,le2025articulateanything, mandi2024real2code,liu2025videoartgs}. Robot See Robot Do, for example, recovers part motion from a static scan and a monocular human demonstration, then plans robot motion to reproduce it~\cite{kerr2024robotsee}. Interactive estimation methods instead use contact to gather articulation evidence ~\cite{hausman2015active,ning2023where2explore,jiang2024dexsim2real2}. These advances motivate a shared representation that connects the robot's accumulated observations to both its high-level decisions and its motion generation.

% Act2See uses an explicit URDF as this structural interface. The URDF describes rigid links, their geometry, and their joint connections. It evolves as the robot interacts with the object. Alongside it, the system stores the active target, task progress, and previous interaction outcomes. A VLM mission planner
% combines these records with the current observation to decide whether to probe for more evidence, manipulate using an estimated joint, or stop interacting with the current target. The action grounder converts the chosen part and joint parameters into a grasp and a linear or revolute motion primitive.

Act2See realizes this shared, spatially grounded representation through an explicit URDF model that is incrementally updated during interaction as shown in Fig.~\ref{fig:teaser}. The URDF encodes the object's rigid links, their geometry, and their kinematic connections, and is revised as new interaction evidence becomes available. Act2See augments this structural model with records of the active target, task progress, and the outcomes of previous interactions. At each step, a VLM-based mission planner combines this accumulated state with the current observation to decide whether to gather additional evidence, manipulate the object using the estimated joint model, or conclude the interaction with the current target. The action grounder then translates the selected part and its joint parameters into a grasp and a corresponding linear or revolute motion primitive.

Our reconstruction goal is therefore not to recover a complete, high-fidelity replica, but to build an articulated model that supports iterative planning and motion generation. Act2See constructs and updates this model using segmented RGB-D observations to estimate coarse link geometry and interaction-induced part motion to infer joint types and parameters. This design prioritizes the information required for manipulation over surface detail. A detailed mesh may still encode an inaccurate joint axis, whereas coarse link geometry paired with accurate joint parameters may be sufficient for successful manipulation. Accordingly, our quantitative evaluation focuses on kinematic estimation and task performance, while geometric completeness is discussed qualitatively. Complete surface and topology recovery lies outside the scope of this work.
% Our reconstruction goal is an articulated model that supports iterative planning and motion generation, rather than a complete, high-fidelity replica of the object. To construct and update this model, Act2See segments each RGB-D observation to estimate coarse geometry for individual links and uses the part motion induced by robot interaction to estimate joint types and parameters. This distinction is important because a geometrically detailed mesh may encode an incorrect hinge, whereas coarse geometry paired with an accurate motion axis may still support successful manipulation. We therefore analyze kinematic estimation and task performance separately from geometric completeness. Complete surface and topology recovery is outside the scope of our quantitative evaluation.
% Our reconstruction objective is an articulated model useful for this process. Segmented RGB-D observations provide coarse part geometry; robot and visual motion provide joint evidence. Recovering a complete, high-fidelity surface model is a separate objective and is not quantitatively evaluated here. This
% distinction matters because an accurate-looking mesh can have an incorrect hinge, while a coarse mesh can still accompany a useful motion axis. We therefore discuss kinematic estimation, task performance, and geometric completeness separately. Complete topology recovery is not evaluated.

The paper makes three contributions:
\begin{itemize}
\item A URDF-centered memory interface that maintains an incrementally updated, spatially grounded model of articulated structure for VLM-based task planning and robot motion generation, while keeping task state and interaction outcomes separate from the physical model.
\item An interaction-driven pipeline that infers joint parameters from robot-induced part motion, aligns segmented RGB-D observations across articulated configurations, and uses the updated model to generate subsequent robot actions.
\item A simulation-based evaluation of kinematic reconstruction and task-level planning, complemented by a real-robot demonstration and an analysis of failures caused by unstable grasps, insufficient observed motion, and inaccurate hinge estimation.
\end{itemize}
% The evaluation characterizes reconstruction and planning within the studied settings, but does not isolate the causal contribution of URDF-centered memory or assess generalization to unseen objects.

% The paper makes three contributions:
% \begin{itemize}
% \item A URDF-centered memory interface that exposes articulated structure to
% both a VLM planner and a trajectory generator, while keeping task and outcome
% state separate from physical model fields.
% \item An interaction-based pipeline that estimates articulation, aligns moving
% RGB-D observations in a canonical configuration, and uses the recovered joint
% parameters to generate subsequent robot motion.
% \item A simulation study of reconstruction and planning, together with a
% real-robot demonstration and an analysis of failures involving grasp stability,
% limited motion, and hinge estimation.
% \end{itemize}
% The current evidence does not establish a causal advantage of URDF memory or
% generalization across unseen objects.

\section{Related Work}
\label{sec:related}

\subsection{Articulated Perception and Reconstruction}

Articulated-object perception estimates which parts move and how their motion
is constrained. Category-level pose estimation and screw-parameter estimation
recover kinematic structure from visual observations
~\cite{li2020category,jain2021screwnet}. Action-oriented representations instead
predict motion cues that a policy can use directly: FlowBot3D estimates dense
articulation flow~\cite{eisner2022flowbot3d}, and GAPartNet identifies
transferable actionable parts~\cite{geng2023gapartnet}.

Explicit reconstruction methods jointly represent part geometry and motion.
DITTO builds articulated digital twins from observations before and after
interaction~\cite{jiang2022ditto}; PARIS recovers part-level shape and motion
from multiple states~\cite{liu2023paris}. URDFormer and Articulate-Anything
construct articulated assets from visual or multimodal input
~\cite{chen2024urdformer,le2025articulateanything}. Real2Code represents the
reconstructed object through generated code~\cite{mandi2024real2code}, while
VideoArtGS reconstructs articulated digital twins from monocular
video~\cite{liu2025videoartgs}. Robot See Robot Do connects reconstruction to
robot execution using a human motion demonstration~\cite{kerr2024robotsee}.
Act2See uses the robot's own interaction to update a model that remains
available for later decisions and motion generation.

\subsection{Interactive Articulation Estimation}

Physical interaction can distinguish kinematic hypotheses that remain ambiguous
in a static view. Hausman et al. select actions to disambiguate articulation
models~\cite{hausman2015active}. Where2Explore learns where to interact with
unseen categories~\cite{ning2023where2explore}; Sim2Real2 and DexSim2Real2
connect active physical modeling to precise manipulation
~\cite{ma2023sim2real2,jiang2024dexsim2real2}. Online estimators combine visual
and proprioceptive information through factor graphs
~\cite{buchanan2024online,buchanan2026online}, and tracking-based systems
refine joint axes during manipulation~\cite{wang2025onlineaxis}.

These works already establish interactive estimation as a route to articulated
manipulation. Act2See builds on that principle. Its focus is the interface
between an explicit articulated model, a VLM mission planner, and an action
grounder. The planner selects interactions using available evidence, but it
does not optimize an information-gain objective or maintain a calibrated
probability distribution over joint hypotheses.

\subsection{Representations for Language-Guided Planning}

VoxPoser translates language and visual information into spatial value maps
for robot motion~\cite{voxposer}. RoboEXP constructs an
action-conditioned scene graph through interactive exploration and uses
explicit memory for planning~\cite{jiang2024roboexp}. Structured memory itself
is therefore not unique to Act2See. We study a narrower representation in
which a part's joint type and geometry are shared between language-level
selection and trajectory generation. A persistent model may avoid repeated
estimation and make the relationship between an observed motion and a later
action explicit. Establishing its advantage over equally informative raw
history would require a separate controlled comparison.

% \section{Problem Formulation}
% \label{sec:problem}

% We consider a robot arm with a parallel gripper and a fixed RGB-D camera facing
% an articulated object. Given a language goal $g$, the robot must interact with
% the object, recover its articulated structure, and use the recovered structure
% in later decisions. In the reported manipulation tasks, the goal is to open the
% selected part until it reaches a specified target articulation state; returning
% the part to its initial closed state is not part of the evaluated task. Each
% interaction is assumed to move one rigid part relative
% to a stationary base through a single prismatic or revolute degree of freedom.
% Flexible parts, moving bases, and simultaneous coupled motion are outside the
% scope of this work.

\section{Problem Formulation}
\label{sec:problem}
We consider a robot arm equipped with a parallel gripper and a fixed RGB-D camera observing an articulated object. Given a language goal $g$, the robot must infer the object's kinematic structure through interaction and use the recovered model to guide subsequent decisions and actions. We assume that each interaction moves a single rigid part relative to a stationary base through one prismatic or revolute degree of freedom. Flexible parts, moving bases, and simultaneous coupled motion are outside the scope of this work.
In the evaluated tasks, the goal is to open a selected part to a specified target joint state, expressed as a displacement for prismatic joints or an angle for revolute joints. Task completion requires reaching this opening target; returning the part to its initial closed state is not evaluated.

At decision step $t$, the system receives
\begin{equation}
\mathcal{Z}_t=(g,\mathcal{O}_t,\mathcal{M}_t,\mathcal{S}_t,\mathcal{F}_t),
\label{eq:state}
\end{equation}
where $\mathcal{O}_t$ is the current RGB-D observation,
$\mathcal{M}_t$ is the articulated model, $\mathcal{S}_t$ records the active target and task progress, and $\mathcal{F}_t$ summarizes previous interaction outcomes. The persistent state is $(\mathcal{M}_t,\mathcal{S}_t,\mathcal{F}_t)$; the current observation is an additional input rather than part of the stored
model.

The planner emits a structured decision
\begin{equation}
d_t=\pi(\mathcal{Z}_t)=(i_t,a_t,c_t),\qquad
a_t\in\{\textsc{probe},\textsc{execute},\textsc{skip}\},
\label{eq:decision}
\end{equation}
where $i_t$ is the target part and $c_t$ is the structural cue supplied to the action grounder. The grounder realizes the decision as a robot trajectory
$\xi_t=\tau(d_t,\mathcal{O}_t,\mathcal{M}_t)$. After execution, the next observation and the measured outcome $y_t$ update the persistent state:
\begin{equation}
(\mathcal{M}_{t+1},\mathcal{S}_{t+1},\mathcal{F}_{t+1})
=\Phi(\mathcal{O}_{t+1},\mathcal{M}_t,\mathcal{S}_t,
\mathcal{F}_t,\xi_t,y_t).
\label{eq:update}
\end{equation}
Here, $t$ indexes completed high-level interactions rather than camera frames or low-level control segments. One issued \textsc{probe} or \textsc{execute} counts as one interaction attempt; \textsc{skip} does not. An action may contain multiple bounded motion chunks, but these chunks are not counted as separate
planner-level attempts.

\section{Method}
\label{sec:method}

\begin{figure*}[t]
\centering
    \includegraphics[width=\linewidth]{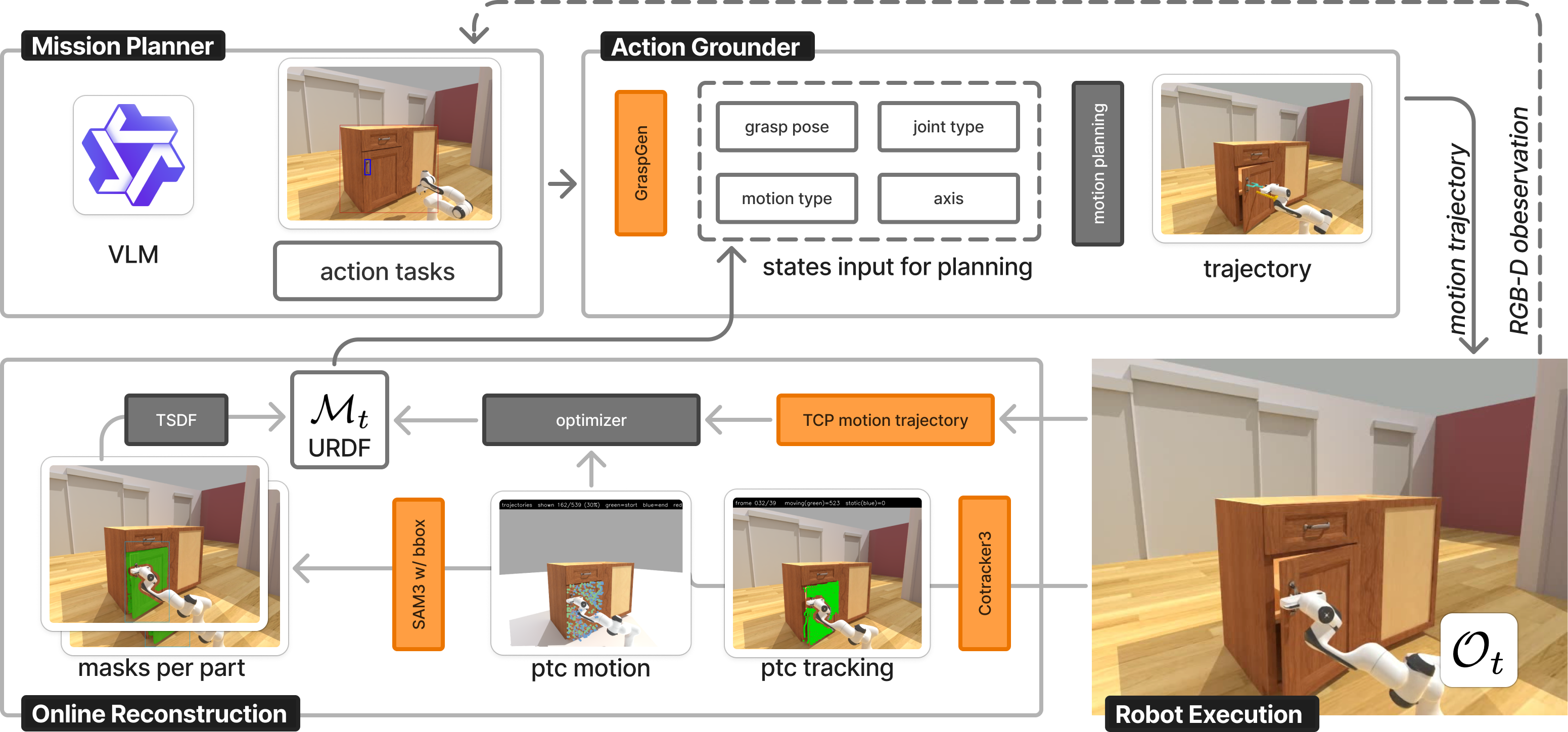}
    \caption{\textbf{Act2See system flow.} 
    The VLM mission planner uses the current observation and persistent state to select a target and decide whether to probe, execute, or skip. The action grounder generates grasp and motion commands, which the robot executes in bounded chunks. CoTracker3 tracks image points (ptc tracking) that are lifted into 3-D to estimate part motion (ptc motion) and joint parameters, with robot motion providing complementary evidence. SAM-based segmentation and pose-aligned TSDF fusion update part geometry. The resulting URDF model, together with task progress and interaction outcomes, informs the next planning decision and subsequent motion generation.
    % The VLM mission planner selects a target and decides whether to probe, execute, or skip using the current observation and persistent state. The action grounder converts this decision into grasp and motion commands, which are executed in bounded chunks. RGB-D observations, tracked rigid-point motion (ptc tracking and ptc motion), robot motion, and interaction outcomes update the articulated model and runtime state used at the next decision step.
    }
    \label{fig:system}
\end{figure*}

Act2See uses interaction both to reveal latent articulation and to build an
explicit model for subsequent planning. Figure~\ref{fig:system} shows the four
stages of the loop: mission planning, action grounding, robot interaction, and
interaction-based model update. The following sections describe the persistent
memory and each stage of this loop.

\subsection{Evolving Articulated Memory and Closed-Loop Interface}

The articulated model $\mathcal{M}_t=\{\mathcal{P}_t,\mathcal{J}_t\}$ contains
the reconstructed parts and their joints. It is initialized with a static root
representing the object base. When an interaction reveals a movable component,
the system adds a part with canonical geometry and a joint hypothesis connecting
it to the base. A prismatic joint is represented by a translation direction. A
revolute joint requires both a direction and a point on the axis, because the
same direction can describe many parallel hinge lines with different motion
paths. Part meshes are stored as external geometry referenced by the URDF.

The URDF encodes the kinematic structure, while $\mathcal{S}_t$ and
$\mathcal{F}_t$ retain information that is needed online but is not a standard
URDF property. The task state records the active target, its estimated joint
coordinate, and the range of motion observed so far. The outcome history records
whether an attempt established a grasp, produced useful object motion, slipped,
or stalled. This separation prevents an execution failure from being mistaken
for an intrinsic object property. In particular, a slipped grasp is not evidence
of a joint limit. The largest displacement observed during interaction is an
\emph{explored range}: it can guide later actions but does not establish the
object's full mechanical travel.

The reconstructed geometry provides an explicit, inspectable description of
the parts and supports model rendering and pose-aligned fusion. The motion
generator below relies on the estimated joint parameters and grasp pose. We do
not assume that unobserved surfaces are recovered, or that mesh detail alone
provides verified collision-free manipulation.

\subsection{VLM Mission Planner}

For the experiments reported in Table~\ref{tab:planning}, all four conditions
use Qwen3-VL-32B as the mission-planning backbone. The mission planner receives the language goal, current RGB-D view, a rendering and textual summary of the articulated model, the current task state, and the outcomes of previous attempts. It selects the next target and one of the three actions in Eq.~\eqref{eq:decision}. Before articulation is known, the structural cue $c_t$ identifies a handle or interaction region. Once a usable joint has been estimated, the cue instead contains the prismatic direction or revolute axis line required by the grounder.

\textsc{Probe} requests a short interaction that makes the target's motion
observable. \textsc{Execute} requests task-directed motion constrained by the
current joint hypothesis and advances the part toward the requested opening
state. \textsc{Skip} ends work on the current target after
the target state has been reached or when further interaction is unwarranted;
it need not terminate
exploration of the whole object. Following an unsuccessful attempt, the planner
can use the updated state and outcome history to retry, select a new grasp,
request another probe, or move to another target. These decisions are produced
from the prompt and available state; the associated scores are not treated as
calibrated probabilities of task success.

Semantic labels such as ``drawer'' and ``door'' may provide the planner with a
joint-type prior, but the direction and spatial location of the joint must still
be inferred from interaction. The present experiments evaluate the complete
closed-loop configurations. They do not isolate a VLM reasoning advantage over
an equally informative non-VLM policy or raw-history representation.

\subsection{Action Grounding and Chunked Robot Interaction}

The action grounder converts the planner's discrete decision into a grasp and a
continuous robot path. It back-projects the target region into a handle point
cloud and uses GraspGen~\cite{graspgen} to propose parallel-jaw grasps.
Candidates are ranked using approach direction, position relative to the
interaction region, and finger alignment. A closure that leaves the gripper
empty is treated as a missed grasp and returned as an interaction outcome.

When no usable joint is available, the robot performs a short pull along the
local outward direction to elicit observable motion. Once the joint has been
estimated, the grounder generates a type-specific path. For a prismatic joint
with unit direction $\mathbf{a}$, the grasp position follows
\begin{equation}
\mathbf{p}(s)=\mathbf{p}_0+s\mathbf{a}.
\label{eq:linear}
\end{equation}
For a revolute joint with unit direction $\mathbf{a}$ and a point
$\mathbf{o}$ on its axis, the path follows
\begin{equation}
\mathbf{p}(\theta)=\mathbf{o}+R(\mathbf{a},\theta)
(\mathbf{p}_0-\mathbf{o}),
\label{eq:arc}
\end{equation}
where $R(\mathbf{a},\theta)$ rotates through $\theta$ about $\mathbf{a}$. The
axis, origin, grasp, and path are expressed in a common robot planning frame.
A rigid grasp also requires compatible end-effector orientation and a
continuous inverse-kinematics solution along the path.

Rather than commanding a long pull until contact is lost, Act2See divides an
execution into bounded action chunks. After each chunk, it acquires a new
observation and checks the gripper and robot feedback, whether the target part
exhibits useful motion, and whether the next segment remains reachable. The
system can then continue, stop, regrasp, or return the outcome for replanning.
The displacement or angle observed across completed chunks updates the explored
range available to later decisions. This design limits the effect of an
incorrect axis and avoids repeatedly commanding motion beyond an already
observed range. For the reported tasks, chunked execution terminates when the
opening target is reached or when the interaction can no longer continue
reliably; it does not include a commanded return to the initial closed state.

Robot motion alone is not a task-success signal. A completed command can
coincide with an empty grasp, slip, or motion of the wrong region. Act2See
therefore records the tool-center-point (TCP) and gripper trace while also
checking visual motion of the target part. These signals describe the executed
interaction and are passed to the reconstruction and state-update stage.

\subsection{Interaction-Based Reconstruction and Memory Update}

\paragraph{Part motion and joint estimation}
The target interaction region is first segmented with SAM2/SAM3
\cite{ravi2024sam2,carion2025sam3}. The mask and calibrated depth initialize
surface points that CoTracker3~\cite{karaev2024cotracker3} follows through the
probe sequence, and the tracked pixels are lifted into 3-D. Using the rigid-part
assumption, Act2See filters points near depth or segmentation boundaries,
points belonging to the robot arm, and tracks inconsistent in 3-D position or
displacement. The remaining motion is fitted with both a prismatic translation
model and a revolute rotation model; their residuals and observed motion select
the joint type, translation direction, or spatial hinge axis. Moving tracks
also prompt a dense SAM mask for the interacted part. The resulting joint
parameters and part observations are then used for pose-aligned geometry fusion
and written to the URDF. TCP motion is retained as complementary evidence when
rigid contact is reliable; the real-robot branch uses visual 3-D motion as its
joint reference.
\paragraph{Pose-aligned geometry and update}
The dense mask and calibrated depth yield a per-frame part point cloud.
Because the part moves during interaction, clouds from different frames
cannot be fused directly in the camera or world frame. Let
$T_i(q_{ik})\in\mathrm{SE}(3)$ map part $i$ from its canonical configuration
to its estimated state $q_{ik}$ in frame $k$. Each observed point is first
mapped back to the canonical configuration,
\begin{equation}
\overline{\mathbf{x}}^{h}_{ik}=T_i(q_{ik})^{-1}\mathbf{x}^{h}_{ik},
\label{eq:canonical}
\end{equation}
and the aligned observations are integrated into a per-part TSDF
volume~\cite{curless1996volumetric}. The stationary base is fused without an
articulation transform. A mesh extracted from each volume is referenced by its
URDF link.

After an interaction, the estimated joint type, axis, canonical part geometry, joint state, explored range, and observed outcome update $(\mathcal{M}_{t+1},\mathcal{S}_{t+1},\mathcal{F}_{t+1})$. The next planner decision can therefore condition on the structure revealed by previous actions, and an execution action can instantiate Eq.~\eqref{eq:linear} or
Eq.~\eqref{eq:arc} from the retained joint parameters. This closes the loop between action and reconstruction. The current study does not claim automatic rollback after every inconsistent observation, monotonic reconstruction improvement with interaction count, or cross-goal transfer.

\section{Experiments}
\label{sec:experiments}

\begin{figure*}[t]
\centering
\includegraphics[width=\linewidth]{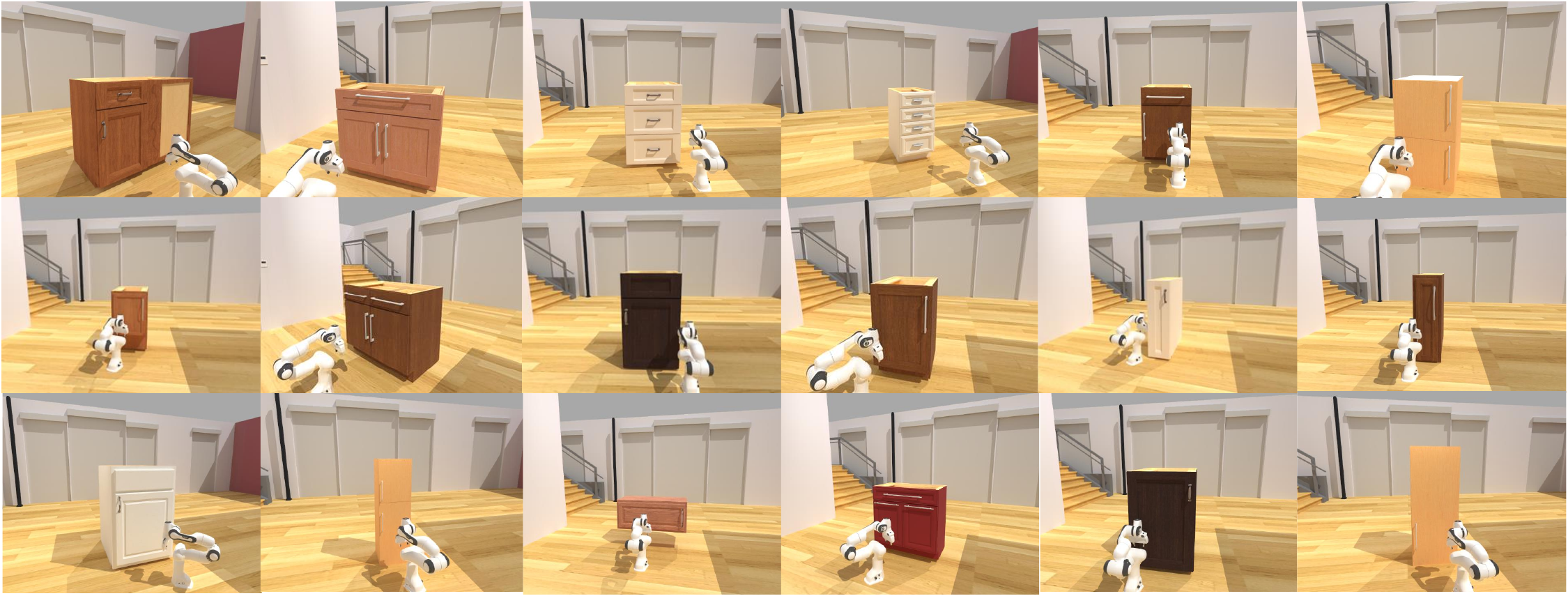}
\caption{Articulated-object simulation scenes used to illustrate the task setting. A single arm interacts with drawers and doors observed by a fixed camera. The image is illustrative and does not specify the quantitative sample set.}
\label{fig:simulation}
\end{figure*}

\subsection{Scope and Experimental Setup}

The evaluation considers two questions: whether robot interaction recovers useful articulation parameters, and how sequential planning and reconstructed structure relate to manipulation performance. Simulated experiments use a Franka Panda arm and articulated cabinets in SAPIEN~\cite{xiang2020sapien}, viewed by a fixed RGB-D camera. The tasks include prismatic drawers and
revolute doors (Fig.~\ref{fig:simulation}). A separate real-robot demonstration examines the perception, probing, estimation, and motion-generation pipeline.

Table~\ref{tab:planning} contains eleven prismatic and eleven revolute cases for each of its four configurations. The reconstruction comparison follows its original evaluation cohort and is reported separately; its rows should not be interpreted as using the manipulation-table cohort.

\subsection{Articulated Reconstruction}

We evaluate whether the reconstructed articulated model captures kinematic structure useful for subsequent manipulation. Table~\ref{tab:legacy_reconstruction} compares Act2See with ArticulateAnything and VideoArtGS on prismatic and revolute parts. Act2See uses RGB-D observations and robot tool-center-point trajectories, whereas VideoArtGS uses RGB input and ArticulateAnything follows its own asset-generation pipeline. The table therefore reports complete systems under their available inputs rather than joint estimators under an identical sensing protocol.

\begin{table*}[t]
\centering
% \vspace{4pt}
\caption{Reported articulated reconstruction comparison. Axis and position entries report mean values. Valid rate is the fraction of cases with the correct joint type and finite evaluable joint parameters. N/A indicates that the revolute-axis position metric is not applicable to the retrieval-based ArticulateAnything output; dashes indicate that no valid revolute estimate was available for the corresponding metric. Because the methods use different sensing inputs, this is a system-level comparison rather than an identical-input estimator ablation.}
\label{tab:legacy_reconstruction}
\small
\renewcommand{\arraystretch}{1.2}
\begin{tabular}{lcc@{}c@{}ccc@{}c@{}c}
\toprule
& \multicolumn{2}{c}{Prismatic Joint Estimation}
& \hspace{24pt}
& \multicolumn{3}{c}{Revolute Joint Estimation}
& \hspace{24pt}
& Runtime (s)$\,\downarrow$ \\
Method
& Axis ($^\circ$)$\,\downarrow$
& Valid Rate (\%)$\,\uparrow$
&
& Axis ($^\circ$)$\,\downarrow$
& Position (cm)$\,\downarrow$
& Valid Rate (\%)$\,\uparrow$
&
& \\
\midrule
ArticulateAnything
& 9.00 & 76.9
&
& \textbf{0.00} & N/A & 100
&
& 181.62 \\
VideoArtGS (RGB input)
& \textbf{1.84} & 76.9
&
& -- & -- & 0
&
& 874.30 \\
\midrule
\textbf{Ours}
& 2.60 & \textbf{100}
&
& 8.69 & \textbf{6.70} & \textbf{100}
&
& \textbf{4.23} \\
\bottomrule
\end{tabular}
\end{table*}

We evaluate joint-axis orientation after expressing the estimated and reference axes in a common coordinate frame. Given a normalized estimated axis $\hat{\mathbf{a}}$ and reference axis
$\mathbf{a}^{\star}$, the unsigned orientation error is

\begin{equation}
e_{\mathrm{axis}}
=
\arccos\left(
\left|
\hat{\mathbf{a}}^{\top}\mathbf{a}^{\star}
\right|
\right).
\end{equation}

The absolute inner product makes the metric invariant to the sign of the axis direction. This metric evaluates axis orientation only and does not determine whether the joint type is correct. For revolute joints, orientation alone is also insufficient because the resulting motion depends on the location of the axis line. We therefore report axis-position error as a separate metric.

Axis error, axis-position error, and valid rate describe different properties. In particular, the ArticulateAnything revolute axis entry should not be read as evidence that Act2See outperforms that method under a controlled common-input protocol. The revolute dashes for VideoArtGS indicate that no valid revolute output was reported in the retained comparison, consistent with its valid rate of zero. The reported runtimes correspond to different system boundaries. 
To compare reconstruction runtimes, we exclude data acquisition and robot execution and measure processing time with the required observations already available. Under this protocol, Act2See takes $4.23$ s to reconstruct the articulated model. Separately, the elapsed time from the start of robot execution to completion of the final reconstruction is $133.11$ s.
% For Act2See, post-interaction reconstruction requires $4.23$ s after the complete video is available, while the end-to-end pipeline requires $133.11$ s from execution start through completion of the final reconstruction.
% For fair comparison, the reported reconstruction time of Act2See is $4.23$ s, measured after the complete interaction video becomes available and excluding data acquisition and robot execution. The elapsed time from the start of robot execution to completion of the final reconstruction is $133.11$ s, which is not comparable with other reconstruction baselines.

The geometric output of Act2See is intended to support manipulation rather than provide a high-fidelity surface model. We do not compare reconstructed meshes with ground-truth surfaces; surface accuracy, completeness, watertightness, and physical contact fidelity therefore remain outside the quantitative evaluation.

% Error values and the reported-valid column describe different quantities. They cannot support a method ranking until their definitions and sample selection are established. Different sensing inputs further limit attribution of a difference to the reconstruction algorithm alone.

% Our reconstruction component is designed to provide the part geometry and joint structure needed for manipulation, rather than a high-fidelity surface model. It fuses the observed surfaces of each part into a canonical configuration and combines the resulting geometry with the estimated joint parameters. Our experiments evaluate the joint estimates and their utility for manipulation, but do not compare the reconstructed meshes against ground-truth surfaces. Consequently, the results do not measure surface accuracy, completeness, or watertightness, nor do they establish that the reconstructed geometry is suitable for physically accurate contact simulation. Evaluating these properties would require a separate geometry benchmark.

\subsection{Ablation Study and Prior-Axis Condition}

Table \ref{tab:planning} compares two ablations against Full Act2See and a prior-axis condition. Without sequential planning executes the initially selected continuous command without replanning from subsequent outcomes. Without reconstruction retains iterative execution but does not use the online reconstructed joint model. Full Act2See uses the recovered joint type and axis to parameterize subsequent actions. Full Act2See + prior axis initializes the current run with the axis estimated and retained from a preceding Act2See interaction with the same articulated part while retaining the remaining execution pipeline. This condition evaluates reuse of a previously estimated axis in a subsequent operation; it does not use simulator ground truth.

% \begin{table}[t]
% \centering
% \vspace{4pt}
% \caption{Comparison of two Act2See ablations, Full Act2See, and a prior-axis condition initialized from an axis estimated and retained during a preceding Act2See interaction with the same articulated part ($n=11$ per joint group and condition). $C$ denotes the available archived outcome measure (\%); $A$ denotes the mean archived condition-specific execution count and is not a matched total-interaction measure across conditions. The two ablations and the prior-axis condition use stored completion flags. $\dagger$ denotes state-based diagnostics for Full Act2See: target-drawer displacement of at least $40\,\mathrm{cm}$ and final door angle of at least $45^\circ$. Full-system counts include pulls and exclude probes.}
% \label{tab:planning}
% \begingroup
% \setlength{\tabcolsep}{2.5pt}
% \begin{tabular}{@{}p{0.43\linewidth}rrrr@{}}
% \toprule
% & \multicolumn{2}{c}{Prismatic} & \multicolumn{2}{c}{Revolute}\\
% Condition & C & A & C & A\\
% \midrule
% Without sequential planning & 81.8 & 1.00 & 0.0 & 1.00\\
% Without reconstruction & 72.7 & 3.73 & 45.5 & 4.45\\
% Full Act2See & $81.8^{\dagger}$ & 1.00
% & $72.7^{\dagger}$ & 2.18\\
% Full Act2See + prior axis & 90.9 & 1.73 & 81.8 & 2.45 \\
% \bottomrule
% \end{tabular}
% \endgroup
% \end{table}

\begin{table}[t]
\centering
% \vspace{4pt}
\caption{
% Comparison of two Act2See ablations, Full Act2See, and a prior-axis condition initialized from an axis estimated and retained during a preceding Act2See interaction with the same articulated part ($n=11$ per joint group and condition). “$C$” denotes the available archived outcome measure (\%); “$A$” denotes the mean archived condition-specific execution count and is not a matched total-interaction measure across conditions. Arrows indicate preferred directions. The two ablations and the prior-axis condition use stored completion flags. $\dagger$ denotes state-based diagnostics for Full Act2See: target-drawer displacement of at least $40\,\mathrm{cm}$ and final door angle of at least $45^\circ$. Full-system counts include pulls and exclude probes.
Comparison of Act2See variants ($n=11$ per joint type and condition). The prior-axis variant reuses an axis estimated in a preceding interaction with the same part. $C$ reports completion (\%, using stored flags for the ablations and prior-axis variant, and state-based criteria for Full Act2See ($\dagger$: drawer displacement $\geq 40,\mathrm{cm}$; door angle $\geq 45^\circ$). $A$ reports mean execution counts, including pulls but excluding probes for Full Act2See. Completion criteria and counting conventions differ across conditions, limiting direct comparison.
}
\label{tab:planning}

\begingroup
\normalsize
\renewcommand{\arraystretch}{1.2}
\setlength{\tabcolsep}{3pt}

\begin{tabularx}{0.9\linewidth}{
  @{}>{\raggedright\arraybackslash}X cccc@{}
}
\toprule
& \multicolumn{2}{c}{Prismatic}
& \multicolumn{2}{c}{Revolute} \\
\cmidrule(lr){2-3}
\cmidrule(lr){4-5}
Condition
& $C\,\uparrow$ & $A\,\downarrow$
& $C\,\uparrow$ & $A\,\downarrow$ \\
\midrule
Without sequential planning
& 81.8 & 1.00 & 0.0 & 1.00 \\

Without reconstruction
& 72.7 & 3.73 & 45.5 & 4.45 \\

Full Act2See
& $81.8^{\dagger}$ & 1.00
& $72.7^{\dagger}$ & 2.18 \\

Full Act2See + prior axis
& 90.9 & 1.73 & 81.8 & 2.45 \\
\bottomrule
\end{tabularx}
\endgroup
\end{table}

Each configuration contains eleven drawer cases and eleven door cases. For Full Act2See, completion is determined using the state-based diagnostics defined in the caption: a target-drawer displacement of at least $40\,\mathrm{cm}$ for prismatic joints and a final door angle of at least $45^\circ$ for revolute joints. Applying these criteria yields $9/11=81.8\%$ and $8/11=72.7\%$, respectively. Means include failed cases. The reported execution count $A$ is a condition-specific counter rather than a matched measure of total interaction cost, because probing, regrasping, and initialization are not represented identically across conditions. The prior-axis condition initializes the current run with the axis estimated and retained from a preceding Act2See interaction with the same articulated part. Because the evaluated conditions do not form a fully matched factorial design, the table supports a system-level comparison of the named configurations rather than an isolated causal estimate of either sequential planning or reconstruction.

\begin{figure*}[t!]
\centering
\begingroup
\setlength{\tabcolsep}{0pt}
\begin{tabular}{@{}c@{\hspace{2pt}}c@{\hspace{2pt}}c@{\hspace{2pt}}c@{\hspace{2pt}}c@{\hspace{3pt}\vrule width 0.4pt\hspace{3pt}}c@{}}
& \scriptsize Initial
& \scriptsize Approach
& \scriptsize Probe
& \scriptsize Final
& \scriptsize Final (Compare Group) \\[1pt]
\scriptsize\shortstack{Prismatic\\drawer}
& \includegraphics[width=0.18\textwidth]{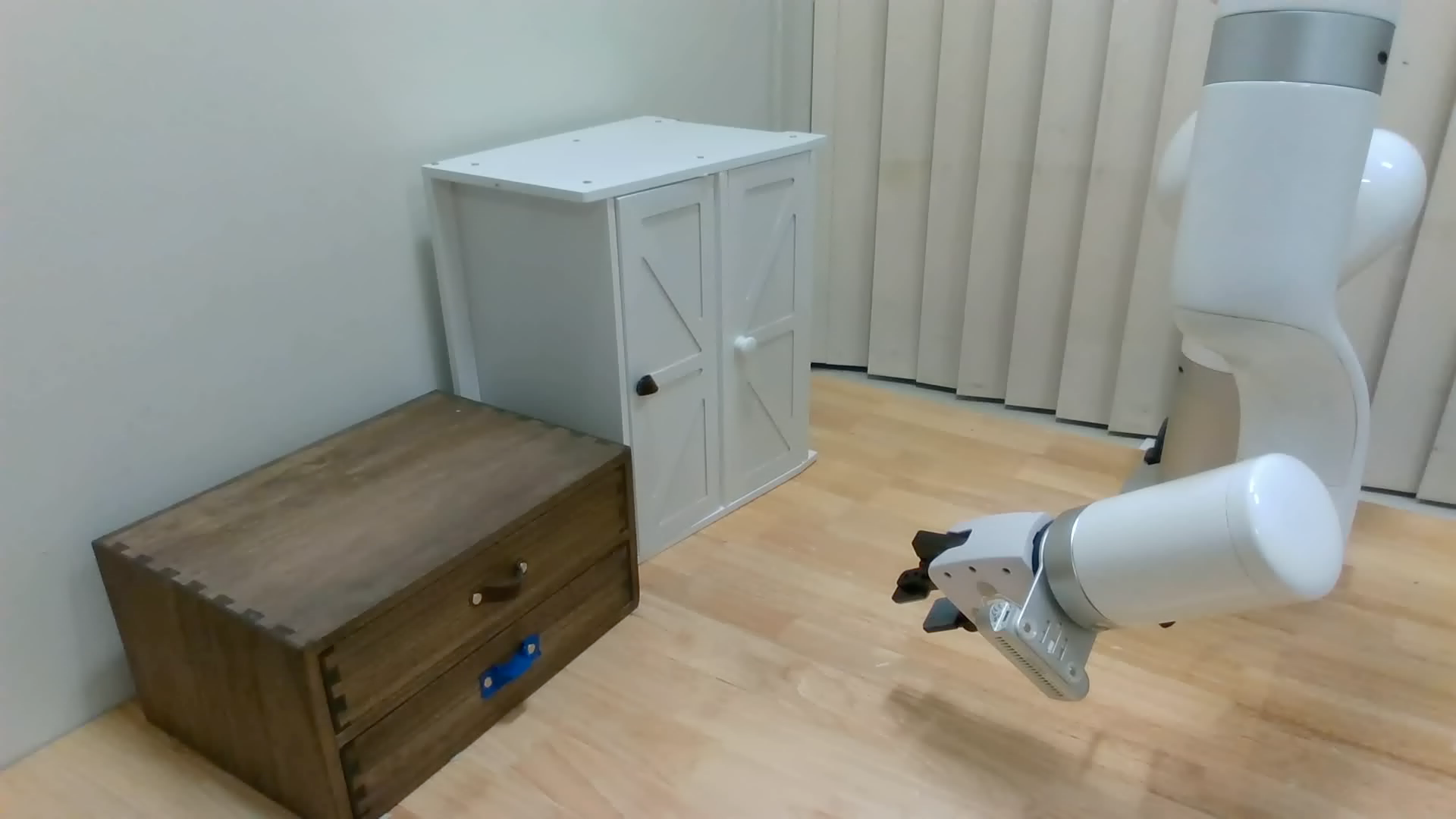}
& \includegraphics[width=0.18\textwidth]{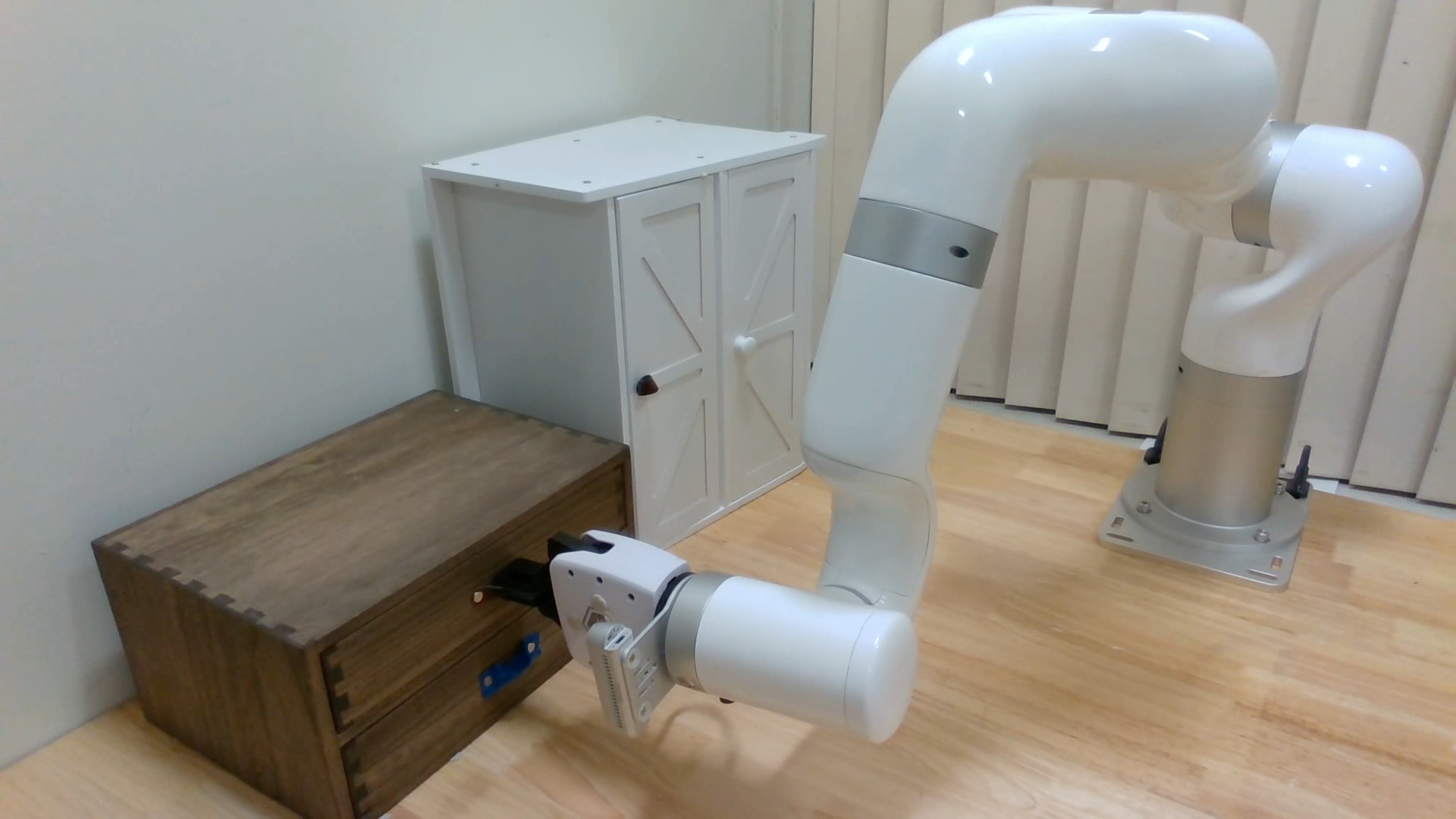}
& \includegraphics[width=0.18\textwidth]{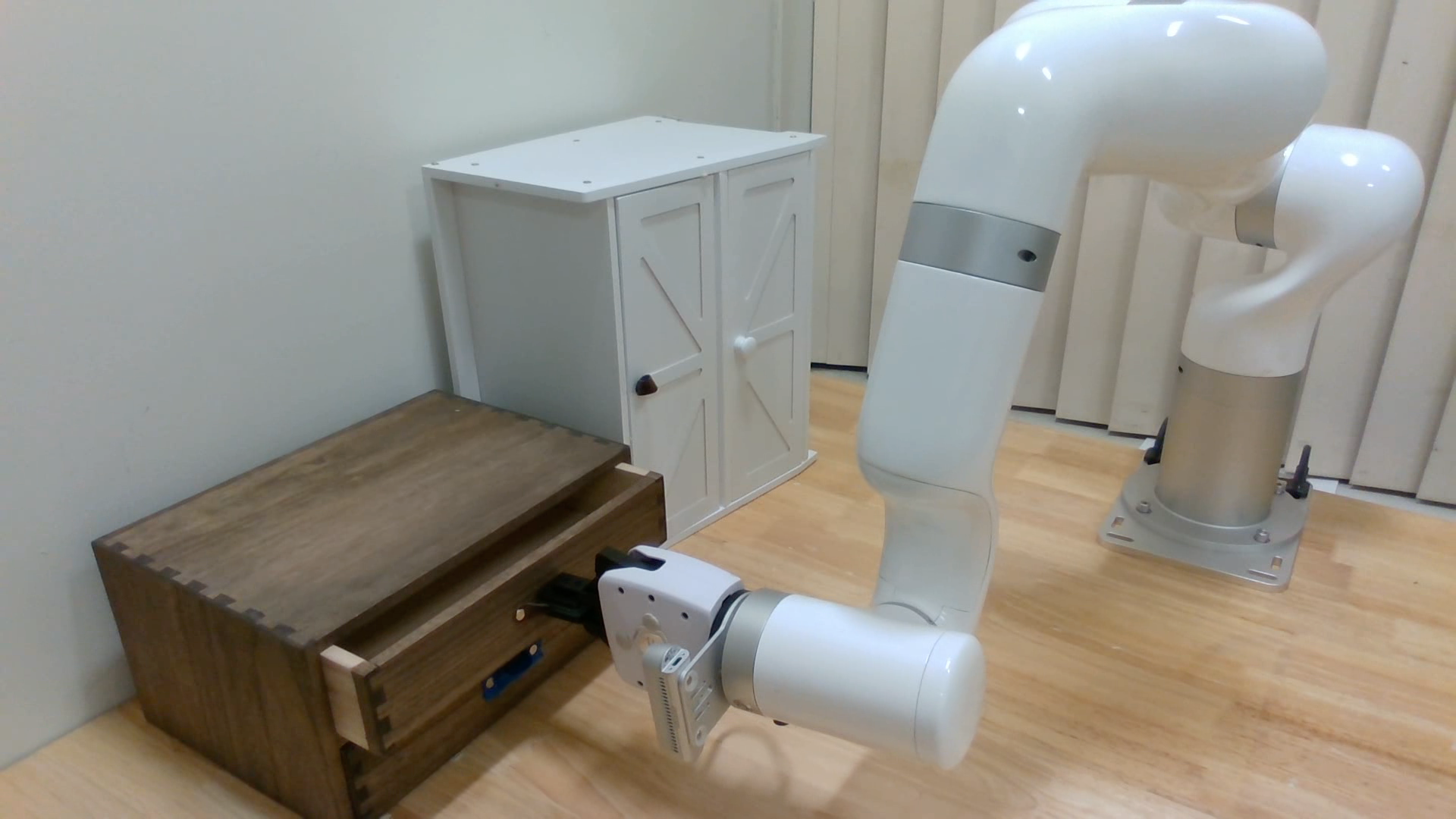}
& \includegraphics[width=0.18\textwidth]{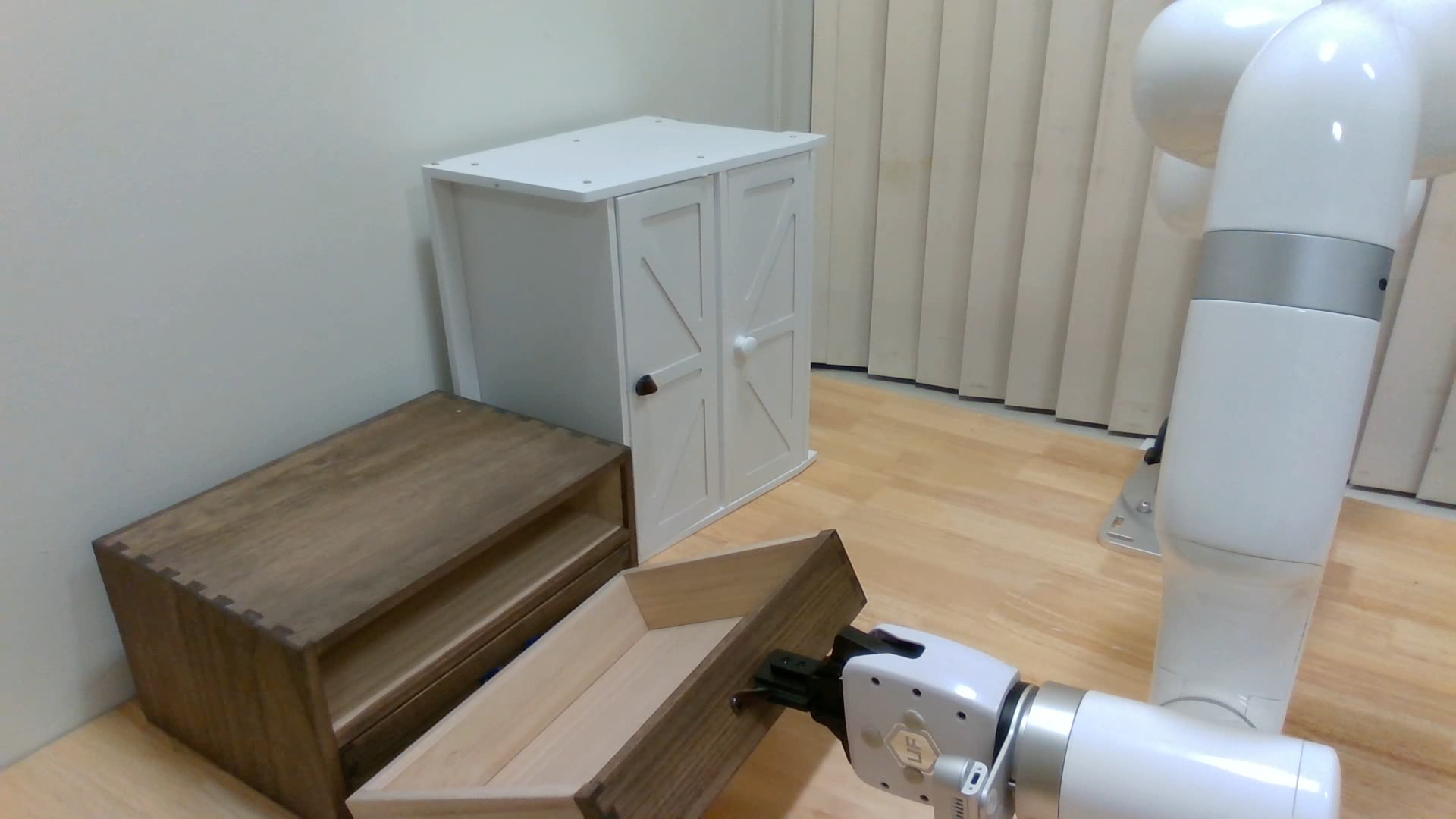}
& \includegraphics[width=0.18\textwidth]{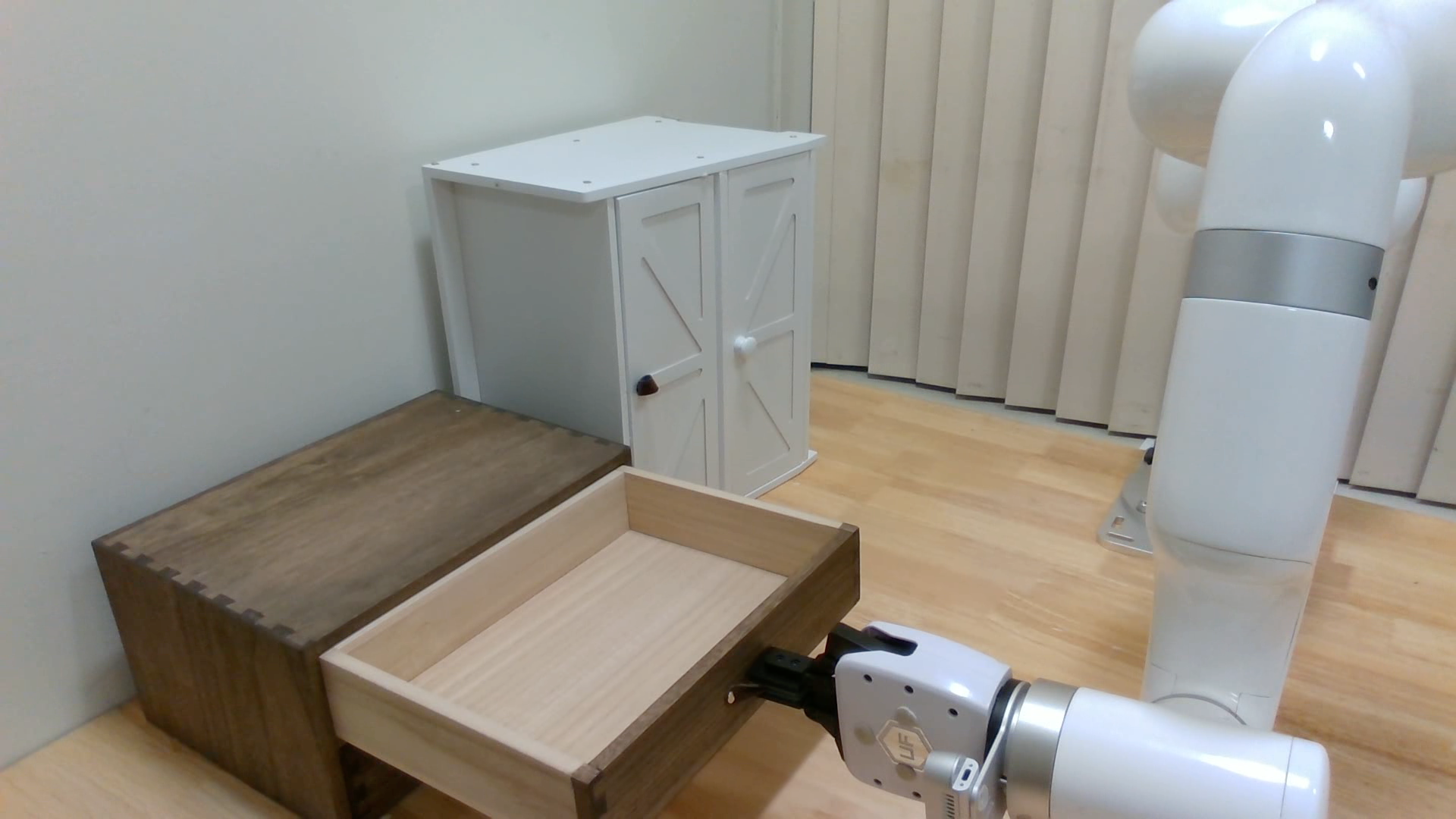} \\[2pt]
\scriptsize\shortstack{Revolute\\door}
& \includegraphics[width=0.18\textwidth]{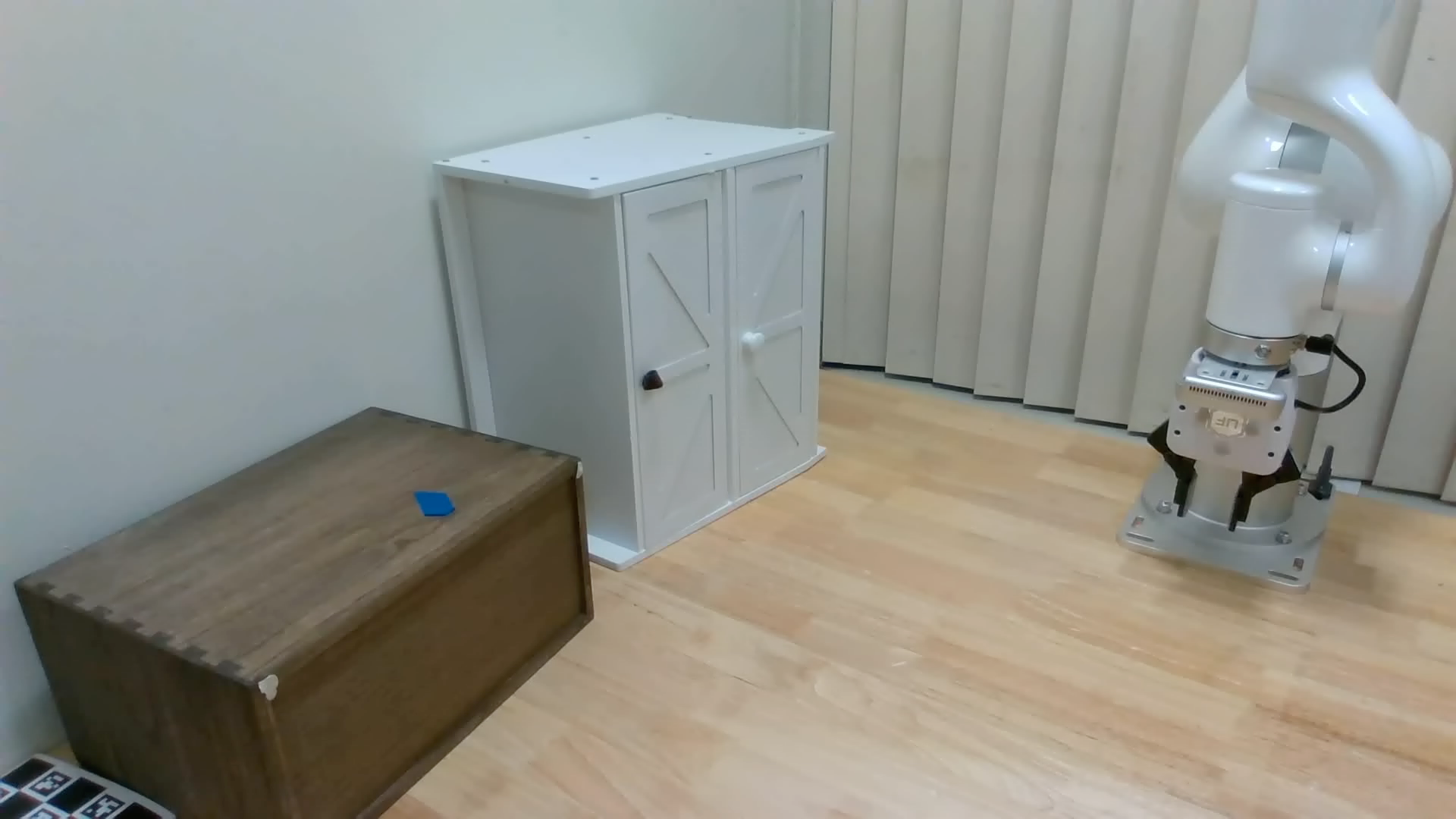}
& \includegraphics[width=0.18\textwidth]{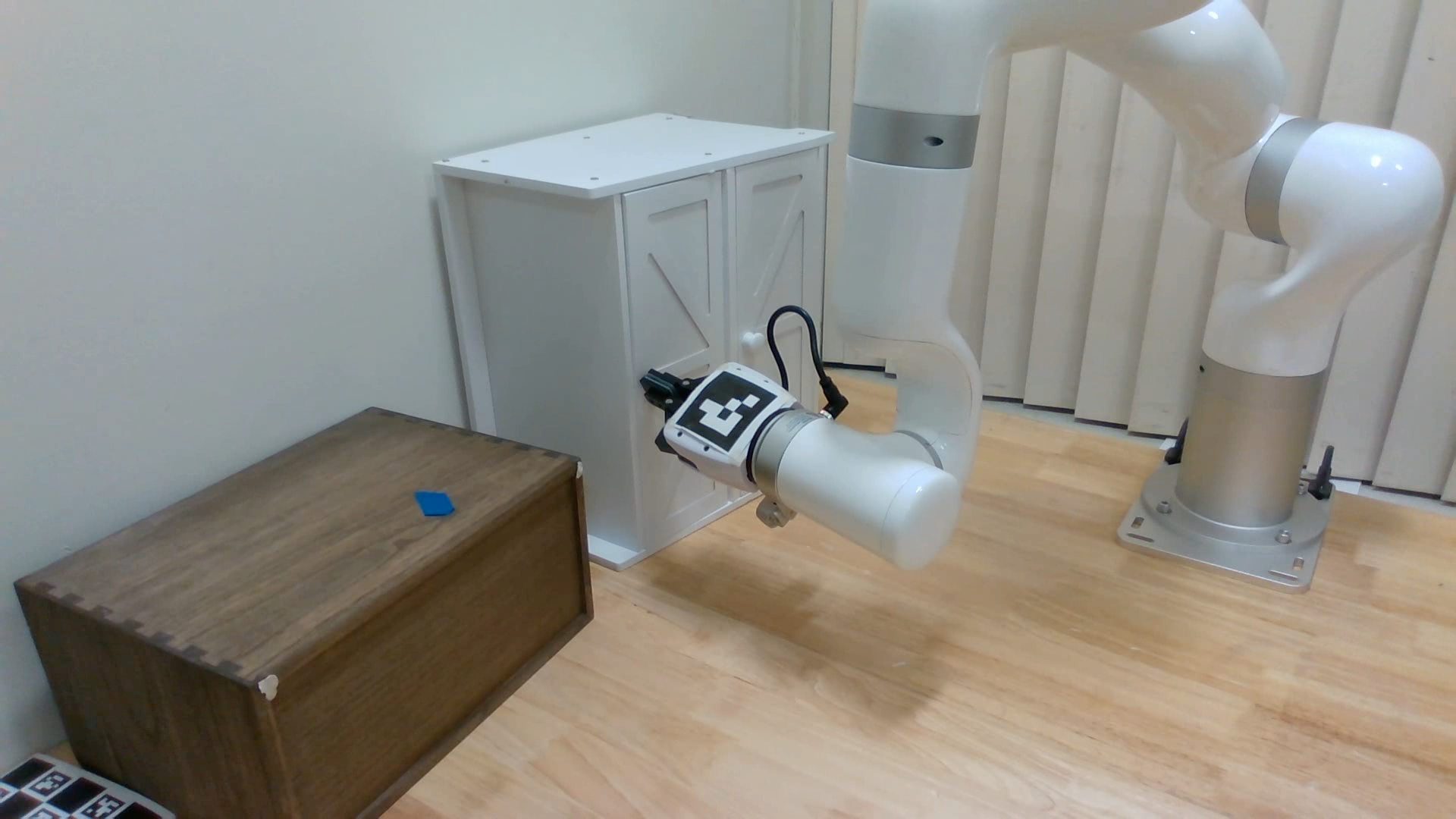}
& \includegraphics[width=0.18\textwidth]{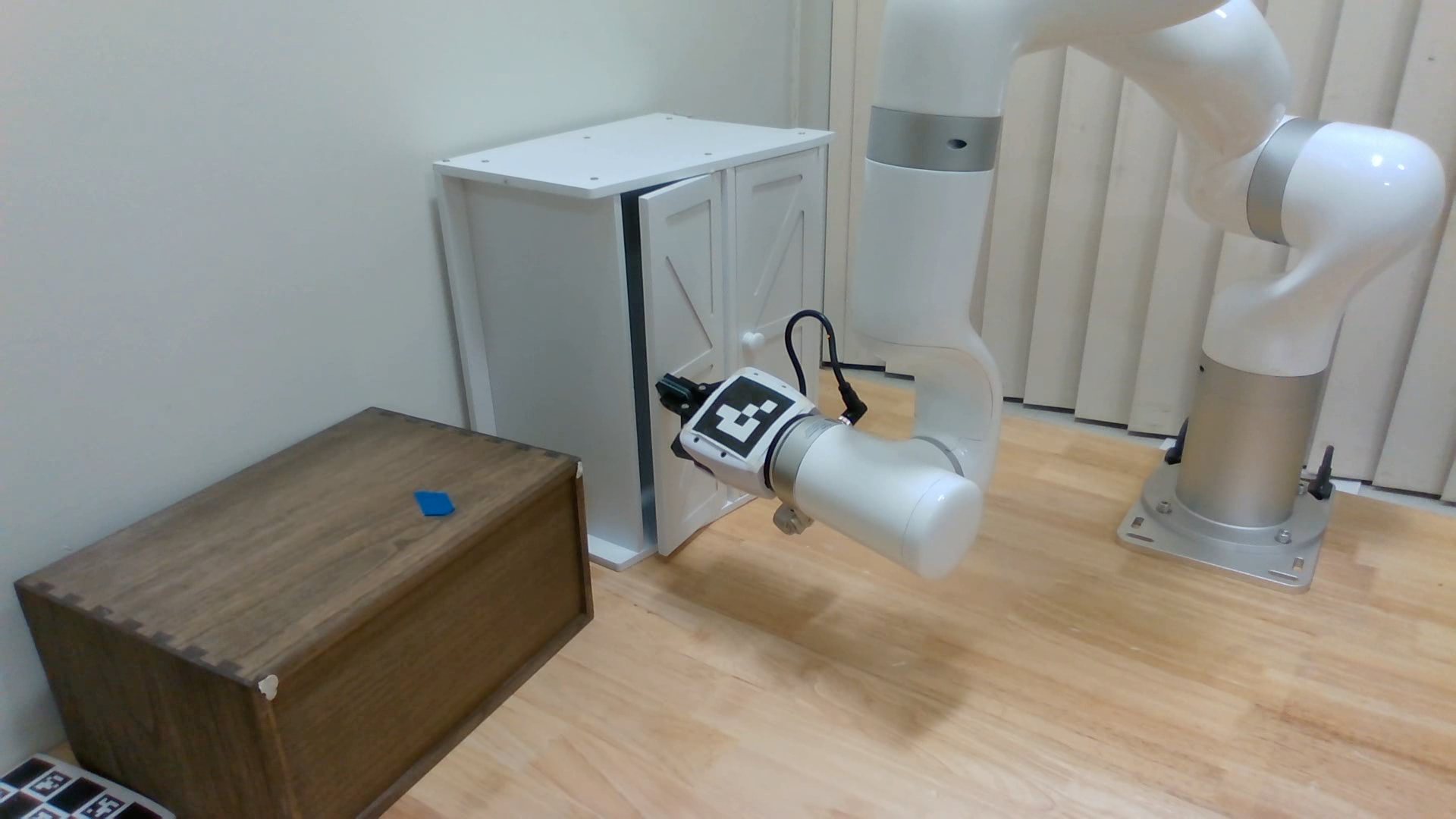}
& \includegraphics[width=0.18\textwidth]{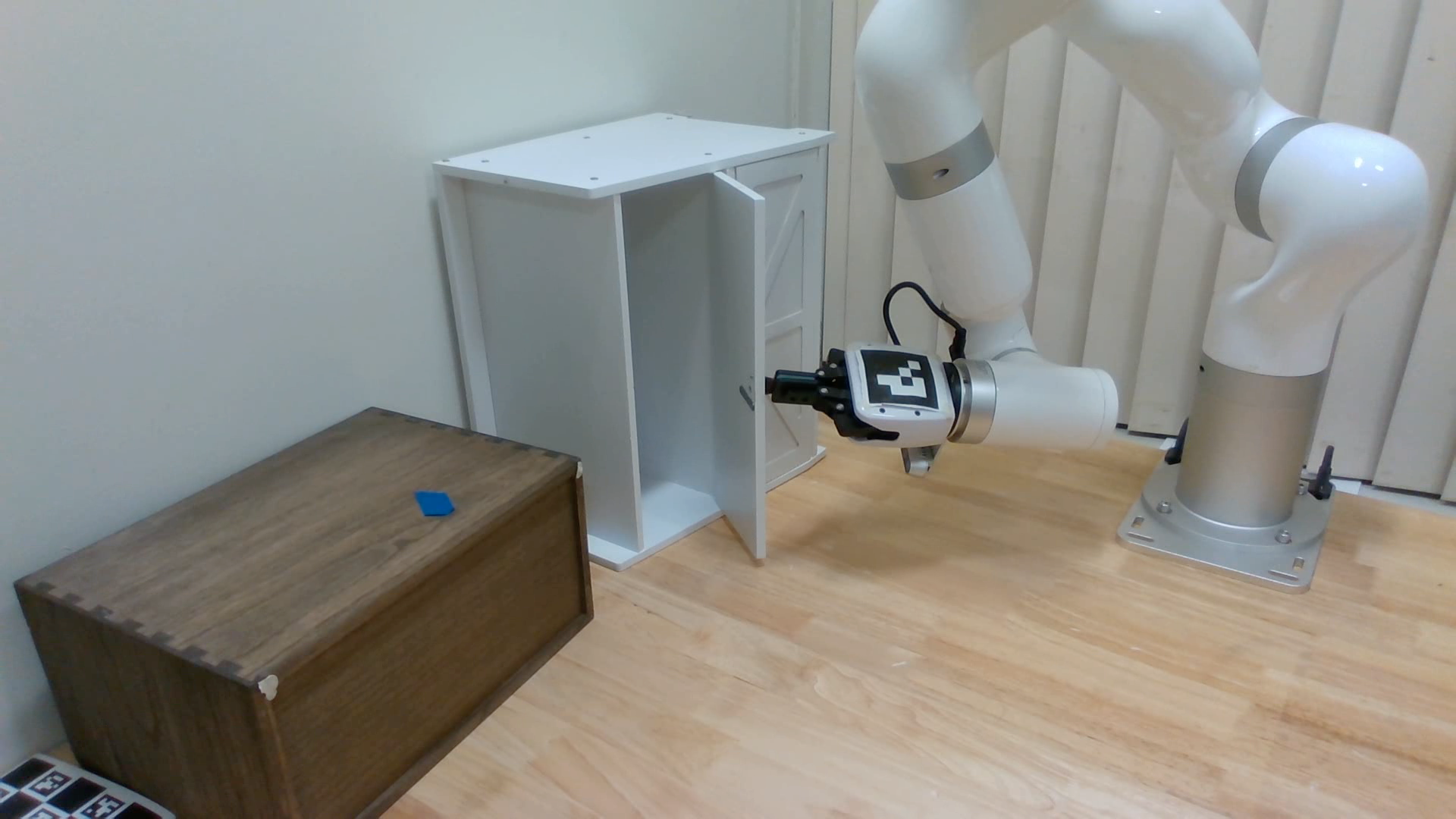}
& \includegraphics[width=0.18\textwidth]{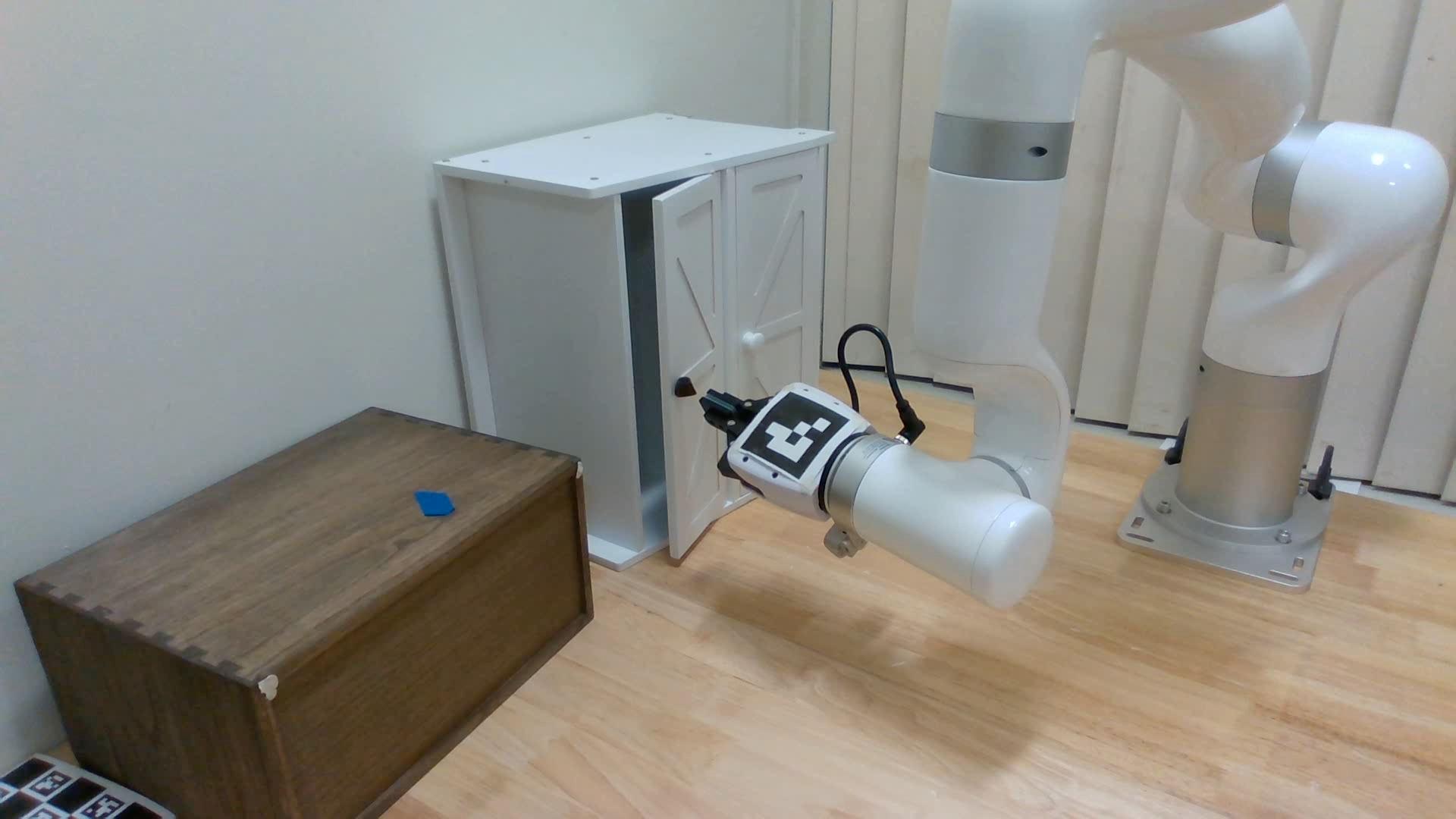}
\end{tabular}
\endgroup
\caption{\textbf{Real-robot interactions.} The top row shows a prismatic drawer and the bottom row a revolute door. In each row, the first four columns show the initial state, approach/grasp, probe, and final state from one standard Act2See run initialized with empty articulated memory. The fifth column shows the final state of a memory control: prior memory from the same setup for the drawer (top), and reconstruction memory disabled between planning decisions for the door (bottom). Every panel is an independently included original video frame. The figure illustrates execution; the $5/5$ drawer and $4/5$ door results in the text are computed over the five standard runs for each object rather than inferred from these frames alone.}
\label{fig:real}
\end{figure*}

\subsection{Real-Robot Evaluation}

% The real-robot system uses a UF850 arm, an xArm parallel gripper, and a fixed
% third-person RealSense RGB-D camera. The perception module localizes the target
% handle, estimates a local surface normal, and generates an approach and grasp.
% The robot first performs a short probe. The system fits the joint type and axis
% from visually tracked 3-D motion after rigid-motion filtering, and then executes
% either a linear pull or an arc about the estimated hinge axis. The hardware
% configuration does not provide force/torque-based compliant control; therefore,
% the real-robot branch does not use the TCP trajectory as a reference for joint
% estimation and instead evaluates the visual 3-D motion of the target part.
% Figure~\ref{fig:real} shows keyframes from the standard and control runs.

The real-robot system consists of a UF850 arm, an xArm parallel gripper, and a fixed third-person RealSense RGB-D camera. The perception module localizes the target handle and estimates its local surface normal to guide the approach and grasp. After a short probe, the system estimates the joint type and axis from tracked 3-D points filtered for rigid-motion consistency, then executes either a linear pull or an arc about the estimated hinge axis. Because the hardware lacks force/torque-based compliant control, TCP motion may not reliably reflect the target part’s constrained motion. The real-robot implementation therefore estimates joint parameters from visual 3-D motion rather than using the TCP trajectory as a reference. Figure~\ref{fig:real} shows keyframes from the standard and control runs.

We evaluate a dark wooden drawer cabinet and a white double-door cabinet purchased from Amazon. For each object, we conduct five Act2See runs under a fixed camera, robot, and object arrangement, resetting the articulated memory before every run. Act2See succeeds in $5/5$ drawer runs and $4/5$ door runs under this setup. Success is a qualitative binary outcome determined by visual inspection of the third-person recording: a run is counted as successful when the target part is clearly opened to the intended terminal state. This criterion does not use a calibrated drawer displacement or door angle. Given the fixed scenes, small number of trials, and qualitative criterion, these results measure repeatability in the reported setups rather than generalization across objects or environments.

For each object, we additionally record one memory-disabled control and one prior-memory control. The memory-disabled condition does not pass the joint type, axis, and motion state recovered in the current interaction to the next planning decision. The prior-memory condition initializes the run with the articulated model and interaction-derived URDF joint limit retained from a preceding run on the same object in the same setup. Because each control contains only one run, we use these examples to illustrate how retained structure changes subsequent behavior, rather than to estimate a difference in control-condition success rates.

Figure~\ref{fig:real} (top) shows Act2See opening a prismatic drawer. Because the drawer lacks a mechanical stop, continued outward motion can pull it entirely out of the cabinet. Each action chunk advances the trajectory by approximately $30\,\mathrm{mm}$. If a chunk fails, the cumulative displacement reached after the last successful chunk is stored in the standard URDF joint-limit field as an empirical operating bound in that direction. In the prior-memory example, this retained bound constrains subsequent motion, and the planner selects \textsc{skip} once it is reached, preventing the drawer from being pulled out again. Although encoded as a URDF joint limit, this value reflects previously observed execution outcomes rather than a verified mechanical limit or safety guarantee.

Figure~\ref{fig:real} (bottom) shows Act2See opening a revolute door. In the standard run, the system identifies the revolute joint and estimates its hinge axis from visual 3-D point motion, then uses these estimates to generate the opening arc. In the illustrated memory-disabled run, the recovered joint type and axis are withheld from the next planning decision. The robot experiences repeated handle slips and requires more than five regrasp attempts before opening the door. These regrasps are recovery operations and are distinct from the planner-level interaction attempts reported in Table~\ref{tab:planning}.

Contact stability and robot kinematics remain practical limitations. Round knobs can slip between the gripper fingers, while flush buttons may offer insufficient purchase for a stable grasp. During a large opening arc, the wrist-yaw joint can reach its limit even if the final end-effector pose is reachable. For drawers, estimating the outward normal from an unsuitable region of the cabinet front can yield an erroneous upward direction; using the local surface of the target part mitigates this failure. These observations underscore the need to assess task completion from the target object's observed motion rather than successful completion of a robot command.

% Figure~\ref{fig:real} (bottom) shows the revolute door. A standard Act2See run
% recovers the revolute type and hinge axis from visual point-cloud motion and
% uses them to generate the opening arc. In the illustrated memory-disabled run,
% the recovered joint type and axis are not supplied to the next planning
% decision. The system consequently experiences repeated handle slips and
% requires more than five regrasp attempts before opening the door. These regrasps
% are recovery operations and are not the planner-level interaction attempts
% reported in Table~\ref{tab:planning}.

% Contact quality remains a practical limitation. Round knobs can slip between
% the fingers, while flush buttons may not provide a stable contact for the
% parallel gripper. During large door arcs, the wrist-yaw joint can reach its
% limit even when the target endpoint is reachable. For drawers, estimating the
% outward normal from an unsuitable crop of the cabinet front can produce an
% upward direction; estimating it from the local surface of the interacted part
% addresses this failure. These cases show why task completion must be judged
% from the target object's observed motion rather than controller completion.

\section{Discussion and Limitations}
\label{sec:discussion}

Act2See uses a shared articulated model to explain observed part motion, align depth observations, and generate subsequent actions. This enables reuse of interaction evidence, but also propagates estimation errors: an inaccurate joint axis can distort both the fused geometry and the commanded trajectory. Improving surface detail alone cannot compensate for an incorrect articulation estimate.

The current formulation assumes a single rigid part moving relative to a stationary base through a prismatic or revolute joint. Short motion segments, occlusion, segmentation errors, and unstable contact can limit the evidence available for joint estimation. Probe selection does not explicitly account for estimation uncertainty, motivating adaptive probing and consistency checks between predicted and observed motion. Coupled joints, flexible parts, and moving bases require extensions to the model and estimator.

The reconstructed URDF captures kinematic structure and observed geometry, but does not identify dynamic properties such as mass and friction. Interaction-derived operating bounds reflect observed execution outcomes rather than verified mechanical limits. The accuracy of the reconstructed geometry and its contribution to manipulation also remain to be quantified.

The real-robot evaluation is limited to two objects in fixed setups. Robustness to changes in object geometry, placement, and viewpoint therefore remains untested and requires broader evaluation.

\section{Conclusion}

Act2See integrates single-arm interaction, articulated reconstruction, and vision-language planning through a persistent, URDF-centered memory. By updating joint estimates and part geometry from interaction evidence, the system connects perception to subsequent motion generation, while maintaining task progress and interaction outcomes as separate runtime state. Simulation experiments and real-robot demonstrations show how this shared representation supports closed-loop manipulation of drawers and doors. Future work will quantify reconstruction fidelity and isolate the benefits of persistent memory through controlled comparisons with matched observations and interaction budgets.

\bibliographystyle{IEEEtran}
\bibliography{references}

@inproceedings{li2020category,
  title     = {Category-Level Articulated Object Pose Estimation},
  author    = {Li, Xiaolong and Wang, He and Yi, Li and Guibas, Leonidas J. and Abbott, A. Lynn and Song, Shuran},
  booktitle = {Proceedings of the IEEE/CVF Conference on Computer Vision and Pattern Recognition (CVPR)},
  pages     = {3706--3715},
  year      = {2020}
}

@inproceedings{jain2021screwnet,
  title     = {{ScrewNet}: Category-Independent Articulation Model Estimation from Depth Images Using Screw Theory},
  author    = {Jain, Ajinkya and Lioutikov, Rudolf and Chuck, Caleb and Niekum, Scott},
  booktitle = {IEEE International Conference on Robotics and Automation (ICRA)},
  pages     = {13670--13677},
  year      = {2021}
}

@inproceedings{eisner2022flowbot3d,
  title     = {{FlowBot3D}: Learning {3D} Articulation Flow to Manipulate Articulated Objects},
  author    = {Eisner, Ben and Zhang, Harry and Held, David},
  booktitle = {Robotics: Science and Systems (RSS)},
  year      = {2022}
}

@inproceedings{geng2023gapartnet,
  title     = {{GAPartNet}: Cross-Category Domain-Generalizable Object Perception and Manipulation via Generalizable and Actionable Parts},
  author    = {Geng, Haoran and Xu, Helin and Zhao, Chengyang and Xu, Chao and Yi, Li and Huang, Siyuan and Wang, He},
  booktitle = {Proceedings of the IEEE/CVF Conference on Computer Vision and Pattern Recognition (CVPR)},
  year      = {2023}
}

@article{chen2024urdformer,
  title   = {{URDFormer}: A Pipeline for Constructing Articulated Simulation Environments from Real-World Images},
  author  = {Chen, Zoey and Walsman, Aaron and Memmel, Marius and Mo, Kaichun and Fang, Alex and Vemuri, Karthikeya and Wu, Alan and Fox, Dieter and Gupta, Abhishek},
  journal = {arXiv preprint arXiv:2405.11656},
  year    = {2024}
}

@inproceedings{le2025articulateanything,
  title     = {Articulate-Anything: Automatic Modeling of Articulated Objects via a Vision-Language Foundation Model},
  author    = {Le, Long and Xie, Jason and Liang, William and Wang, Hung-Ju and Yang, Yue and Ma, Yecheng Jason and Vedder, Kyle and Krishna, Arjun and Jayaraman, Dinesh and Eaton, Eric},
  booktitle = {International Conference on Learning Representations (ICLR)},
  year      = {2025}
}

@article{mandi2024real2code,
  title   = {{Real2Code}: Reconstruct Articulated Objects via Code Generation},
  author  = {Mandi, Zhao and Weng, Yijia and Bauer, Dominik and Song, Shuran},
  journal = {arXiv preprint arXiv:2406.08474},
  year    = {2024}
}

@article{liu2025videoartgs,
  title   = {{VideoArtGS}: Building Digital Twins of Articulated Objects from Monocular Video},
  author  = {Liu, Yu and Jia, Baoxiong and Lu, Ruijie and Gan, Chuyue and Chen, Huayu and Ni, Junfeng and Zhu, Song-Chun and Huang, Siyuan},
  journal = {arXiv preprint arXiv:2509.17647},
  year    = {2025}
}

@inproceedings{hausman2015active,
  title     = {Active Articulation Model Estimation through Interactive Perception},
  author    = {Hausman, Karol and Niekum, Scott and Osentoski, Sarah and Sukhatme, Gaurav S.},
  booktitle = {IEEE International Conference on Robotics and Automation (ICRA)},
  pages     = {3305--3312},
  year      = {2015},
  doi       = {10.1109/ICRA.2015.7139655}
}

@inproceedings{jiang2022ditto,
  title     = {{DITTO}: Building Digital Twins of Articulated Objects from Interaction},
  author    = {Jiang, Zhenyu and Hsu, Cheng-Chun and Zhu, Yuke},
  booktitle = {Proceedings of the IEEE/CVF Conference on Computer Vision and Pattern Recognition (CVPR)},
  pages     = {5616--5626},
  year      = {2022}
}

@article{liu2023paris,
  title   = {{PARIS}: Part-Level Reconstruction and Motion Analysis for Articulated Objects},
  author  = {Liu, Jiayi and Mahdavi-Amiri, Ali and Savva, Manolis},
  journal = {arXiv preprint arXiv:2308.07391},
  year    = {2023}
}

@inproceedings{ma2023sim2real2,
  title     = {{{Sim2Real}$^2$}: Actively Building Explicit Physics Model for Precise Articulated Object Manipulation},
  author    = {Ma, Liqian and Meng, Jiaojiao and Liu, Shuntao and Chen, Weihang and Xu, Jing and Chen, Rui},
  booktitle = {IEEE International Conference on Robotics and Automation (ICRA)},
  pages     = {11698--11704},
  year      = {2023},
  doi       = {10.1109/ICRA48891.2023.10160370}
}

@article{jiang2024dexsim2real2,
  title   = {{{DexSim2Real}$^2$}: Building Explicit World Model for Precise Articulated Object Dexterous Manipulation},
  author  = {Jiang, Taoran and Guan, Yixuan and Ma, Liqian and Xu, Jing and Meng, Jiaojiao and Chen, Weihang and Zeng, Zecui and Li, Lusong and Wu, Dan and Chen, Rui},
  journal = {arXiv preprint arXiv:2409.08750},
  year    = {2024}
}

@inproceedings{ning2023where2explore,
  title     = {{Where2Explore}: Few-Shot Affordance Learning for Unseen Novel Categories of Articulated Objects},
  author    = {Ning, Chuanruo and Wu, Ruihai and Lu, Haoran and Mo, Kaichun and Dong, Hao},
  booktitle = {Advances in Neural Information Processing Systems (NeurIPS)},
  year      = {2023}
}

@inproceedings{buchanan2024online,
  title     = {Online Estimation of Articulated Objects with Factor Graphs Using Vision and Proprioceptive Sensing},
  author    = {Buchanan, Russell and R{\"o}fer, Adrian and Moura, Jo{\~a}o and Valada, Abhinav and Vijayakumar, Sethu},
  booktitle = {IEEE International Conference on Robotics and Automation (ICRA)},
  year      = {2024}
}

@article{buchanan2026online,
  title   = {Online Estimation and Manipulation of Articulated Objects},
  author  = {Buchanan, Russell and R{\"o}fer, Adrian and Moura, Jo{\~a}o and Valada, Abhinav and Vijayakumar, Sethu},
  journal = {Autonomous Robots},
  volume  = {50},
  note    = {Article 13},
  year    = {2026},
  doi     = {10.1007/s10514-025-10233-4}
}

@article{wang2025onlineaxis,
  title   = {Articulated Object Manipulation Using Online Axis Estimation with {SAM2}-Based Tracking},
  author  = {Wang, Xi and Chen, Tianxing and Yu, Qiaojun and Xu, Tianling and Chen, Zanxin and Fu, Yiting and He, Ziqi and Lu, Cewu and Mu, Yao and Luo, Ping},
  journal = {arXiv preprint arXiv:2409.16287},
  year    = {2025}
}

@article{karaev2024cotracker3,
  title     = {{CoTracker3}: Simpler and Better Point Tracking by Pseudo-Labelling Real Videos},
  author    = {Karaev, Nikita and Makarov, Iurii and Wang, Jianyuan and Neverova, Natalia and Vedaldi, Andrea and Rupprecht, Christian},
  journal   = {arXiv preprint arXiv:2410.11831},
  year      = {2024}
}

@article{ravi2024sam2,
  title     = {{SAM} 2: Segment Anything in Images and Videos},
  author    = {Ravi, Nikhila and Gabeur, Valentin and Hu, Yuan-Ting and Hu, Ronghang and Ryali, Chaitanya and Ma, Tengyu and Khedr, Haitham and R{\"a}dle, Roman and Rolland, Chloe and Gustafson, Laura and Mintun, Eric and Pan, Junting and Alwala, Kalyan Vasudev and Carion, Nicolas and Wu, Chao-Yuan and Girshick, Ross and Doll{\'a}r, Piotr and Feichtenhofer, Christoph},
  journal   = {arXiv preprint arXiv:2408.00714},
  year      = {2024}
}

@inproceedings{curless1996volumetric,
  title     = {A Volumetric Method for Building Complex Models from Range Images},
  author    = {Curless, Brian and Levoy, Marc},
  booktitle = {Proceedings of the 23rd Annual Conference on Computer Graphics and Interactive Techniques (SIGGRAPH '96)},
  pages     = {303--312},
  year      = {1996},
  publisher = {ACM},
  doi       = {10.1145/237170.237269}
}

@article{carion2025sam3,
  title   = {{SAM} 3: Segment Anything with Concepts},
  author  = {Carion, Nicolas and Gustafson, Laura and Hu, Yuan-Ting and Debnath, Shoubhik and Hu, Ronghang and Suris, Didac and Ryali, Chaitanya and Alwala, Kalyan Vasudev and Khedr, Haitham and Huang, Andrew and Lei, Jie and Ma, Tengyu and Guo, Baishan and Kalla, Arpit and Marks, Markus and Greer, Joseph and Wang, Meng and Sun, Peize and R{\"a}dle, Roman and Afouras, Triantafyllos and Mavroudi, Effrosyni and Xu, Katherine and Wu, Tsung-Han and Zhou, Yu and Momeni, Liliane and Hazra, Rishi and Ding, Shuangrui and Vaze, Sagar and Porcher, Francois and Li, Feng and Li, Siyuan and Kamath, Aishwarya and Cheng, Ho Kei and Doll{\'a}r, Piotr and Ravi, Nikhila and Saenko, Kate and Zhang, Pengchuan and Feichtenhofer, Christoph},
  journal = {arXiv preprint arXiv:2511.16719},
  year    = {2025}
}

@article{graspgen,
  title = {{GraspGen}: A Diffusion-based Framework for 6-DOF Grasping with On-Generator Training},
  author = {Murali, Adithyavairavan and Sundaralingam, Balakumar and Chao, Yu-Wei and Yuan, Wentao and Yamada, Jun and Carlson, Mark and Ramos, Fabio and Birchfield, Stan and Fox, Dieter and Eppner, Clemens},
  journal = {arXiv preprint arXiv:2507.13097},
  year = {2025},
  url = {https://arxiv.org/abs/2507.13097}
}

@inproceedings{jiang2024roboexp,
  title     = {RoboEXP: Action-Conditioned Scene Graph via Interactive Exploration for Robotic Manipulation},
  author    = {Jiang, Hanxiao and Huang, Binghao and Wu, Ruihai and Li, Zhuoran and Garg, Shubham and Nayyeri, Hooshang and Wang, Shenlong and Li, Yunzhu},
  booktitle = {Conference on Robot Learning (CoRL)},
  year      = {2024}
}

@inproceedings{xiang2020sapien,
  author = {Xiang, Fanbo and Qin, Yuzhe and Mo, Kaichun and Xia, Yikuan and Zhu, Hao and Liu, Fangchen and Liu, Minghua and Jiang, Hanxiao and Yuan, Yifu and Wang, He and Yi, Li and Chang, Angel X. and Guibas, Leonidas J. and Su, Hao},
  title = {{SAPIEN}: A {SimulAted Part-Based Interactive ENvironment}},
  booktitle = {Proceedings of the IEEE/CVF Conference on Computer Vision and Pattern Recognition (CVPR)},
  year = {2020}
}

@misc{lmm3dp,
      title={Integrating LMM Planners and 3D Skill Policies for Generalizable Manipulation}, 
      author={Yuelei Li and Ge Yan and Annabella Macaluso and Mazeyu Ji and Xueyan Zou and Xiaolong Wang},
      year={2025},
      eprint={2501.18733},
      archivePrefix={arXiv},
      primaryClass={cs.RO},
      url={https://arxiv.org/abs/2501.18733}, 
}

@misc{voxposer,
      title={VoxPoser: Composable 3D Value Maps for Robotic Manipulation with Language Models}, 
      author={Wenlong Huang and Chen Wang and Ruohan Zhang and Yunzhu Li and Jiajun Wu and Li Fei-Fei},
      year={2023},
      eprint={2307.05973},
      archivePrefix={arXiv},
      primaryClass={cs.RO},
      url={https://arxiv.org/abs/2307.05973}, 
}

@misc{openvla,
      title={OpenVLA: An Open-Source Vision-Language-Action Model}, 
      author={Moo Jin Kim and Karl Pertsch and Siddharth Karamcheti and Ted Xiao and Ashwin Balakrishna and Suraj Nair and Rafael Rafailov and Ethan Foster and Grace Lam and Pannag Sanketi and Quan Vuong and Thomas Kollar and Benjamin Burchfiel and Russ Tedrake and Dorsa Sadigh and Sergey Levine and Percy Liang and Chelsea Finn},
      year={2024},
      eprint={2406.09246},
      archivePrefix={arXiv},
      primaryClass={cs.RO},
      url={https://arxiv.org/abs/2406.09246}, 
}

@misc{xu2024vlmgroundervlmagentzeroshot,
      title={VLM-Grounder: A VLM Agent for Zero-Shot 3D Visual Grounding}, 
      author={Runsen Xu and Zhiwei Huang and Tai Wang and Yilun Chen and Jiangmiao Pang and Dahua Lin},
      year={2024},
      eprint={2410.13860},
      archivePrefix={arXiv},
      primaryClass={cs.CV},
      url={https://arxiv.org/abs/2410.13860}, 
}

@misc{peract,
      title={Perceiver-Actor: A Multi-Task Transformer for Robotic Manipulation}, 
      author={Mohit Shridhar and Lucas Manuelli and Dieter Fox},
      year={2022},
      eprint={2209.05451},
      archivePrefix={arXiv},
      primaryClass={cs.RO},
      url={https://arxiv.org/abs/2209.05451}, 
}

@misc{kerr2024robotsee,
      title={Robot See Robot Do: Imitating Articulated Object Manipulation with Monocular 4D Reconstruction}, 
      author={Justin Kerr and Chung Min Kim and Mingxuan Wu and Brent Yi and Qianqian Wang and Ken Goldberg and Angjoo Kanazawa},
      year={2024},
      eprint={2409.18121},
      archivePrefix={arXiv},
      primaryClass={cs.RO},
      url={https://arxiv.org/abs/2409.18121}, 
}
\end{document}